\documentclass[10pt,twocolumn,letterpaper]{article}

\usepackage[pagenumbers]{cvpr}      

\newcommand{\red}[1]{{\color{red}#1}}
\newcommand{\todo}[1]{{\color{red}#1}}
\newcommand{\KG}[1]{{\color{magenta}#1}}
\newcommand{\AS}[1]{{\color{cyan}#1}}
\newcommand{\TODO}[1]{\textbf{\color{red}[TODO: #1]}}
\newcommand{\KGnote}[1]{\textbf{\color{blue}[KG: #1]}}
\newcommand{\ASnote}[1]{\textbf{\color{orange}[AS: #1]}}
\newcommand{\method}{\textsc{Video-GRASP}}

\usepackage{colortbl}
\definecolor{bestgreen}{HTML}{1B9E77}
\newcommand{\hc}[2]{\cellcolor{bestgreen!#1}#2}
\newcommand{\se}[1]{\,{\normalsize$\pm$#1}}

\renewcommand{\KGnote}[1]{}
\renewcommand{\ASnote}[1]{}
\renewcommand{\KG}[1]{}
\renewcommand{\AS}[1]{}
\renewcommand{\TODO}[1]{}
\renewcommand{\todo}[1]{}
\renewcommand{\red}[1]{}

\usepackage{titletoc}

\definecolor{cvprblue}{rgb}{0.21,0.49,0.74}
\usepackage[pagebackref,breaklinks,colorlinks,allcolors=cvprblue]{hyperref}

\def\confName{CVPR}
\def\confYear{2027}

\title{\method{}: Learning to Compose Evidence\\ for Detailed Human Activity Understanding} 

\author{
    Arjun Somayazulu \qquad Kristen Grauman\\[6pt]
    UT Austin
}

\begin{document}
\maketitle
\begin{abstract}
Vision-language models (VLMs) excel at event-level video understanding but struggle with detailed human activity, where critical evidence about body motion and human–object interactions is not explicit in sampled frames. We formulate this challenge as \it{compositional evidence acquisition}: deciding not only which perception tools to use, but what person, hand, joint, and time window to inspect. Unlike prior tool-augmented VLMs that retrieve frames or generic scene-level cues, compositional queries can return accurate yet irrelevant evidence, and even relevant evidence is ineffective unless the answer uses it. We introduce \method{}, a VLM that learns compositional tool use through a novel reinforcement-learning reward measuring both improvement over tool-free answering and the answer's sensitivity to measured evidence. Across benchmarks spanning body motion, repetition counting, and hand-object interaction, \method{} outperforms strong grounded-reasoning and tool-augmented baselines, establishing a unified approach to detailed human activity understanding. Project page: \url{https://vision.cs.utexas.edu/projects/video_grasp/}.
\end{abstract}
\vspace{0pt plus 24pt}

\section{Introduction}
\label{sec:intro}
\begin{figure}[h]
\centering
\includegraphics[width=\columnwidth]{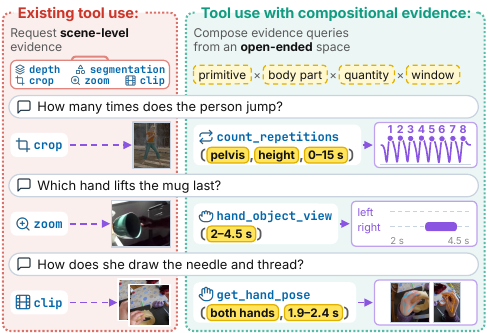}
\caption{\textbf{Existing tool-use vs.\ composed tool-use.} Existing tool-augmented VLMs call tools that return scene-level evidence. \method{} instead composes tool arguments to  extract measurements tailored to a person's body, movement, and object interactions. We learn to compose tool arguments via a reward that credits the tool call by how sensitive the answer is to the returned evidence under perturbations to the tool's returned evidence.
}
\label{fig:concept}
\end{figure}

Vision-language models (VLMs) have advanced rapidly in video understanding, describing events, localizing them in time, and reasoning about how they unfold~\cite{llavavideo,timechat,videor1}. Yet questions about detailed human activity remain challenging~\cite{motionbench,favorbench,handyvqa}: \textit{which knee was bent before takeoff?} \textit{Which hand released the cup first?} \textit{How many repetitions did the actor complete?} Such questions arise wherever people are observed, from assessing skill~\cite{egoexo4d, exact} to teaching robots from human video~\cite{mimicplay}, and state-of-the-art models struggle on even simple questions in this domain~\cite{motionblind}.

These questions share a common property: their answers rely on \textit{measurements of movement and contact}, such as how many times an arm rises or when a hand-object contact ends. Such measurements can be subtle, as hands and contacts often occupy small regions of a frame~\cite{motiono} and motion unfolds between sampled frames.  Furthermore, obtaining the right measurement requires composing arguments from an open-ended space of possibilities: the body part, signal (e.g., speed or angle), and temporal window must all be specified to answer the question.

Yet existing work emphasizes frame selection and generic enumerated tools. Recent methods strengthen perception via denser frame sampling~\cite{f16,motionbench}, adding pose as an input stream~\cite{motionllm,llamo,unipose,pivit}, or grounding reasoning in object bounding boxes and trajectories~\cite{motiono,openo3video}. Other work acquires additional evidence on demand with tools that return general scene-level properties such as depth, segmentation, object detections, or visual crops~\cite{deepeyes,codev,sage,longvt}, or by executing programs that compose such modules in code~\cite{visprog,vipergpt,pyvision,spatialclaw} (Fig.~\ref{fig:concept}).
Such scene-level evidence is forgiving; a poorly chosen call can still add useful perceptual evidence. Accordingly, existing rewards for tool-use widely encourage calls~\cite{deepeyes,pixelreasoner} or merely limit their number~\cite{pixelreasoner,videostaragent}, without checking whether a call's result informed the answer.

Acquiring compositional evidence introduces new challenges. The space of possible calls is open-ended, and composition is highly \textit{brittle}; examining the wrong joint, temporal window, or contact moment may yield plausible but irrelevant evidence, misleading the reasoning. Conversely, a correct and relevant measurement may be ignored in favor of the model's own reading of the frames~\cite{illusion,codev}.  Thus, broadly rewarding tool-use is insufficient for learning to effectively compose tool queries given an open-ended space of possible arguments to the tool.

\begin{figure*}[ht]
\centering
\includegraphics[width=\textwidth]{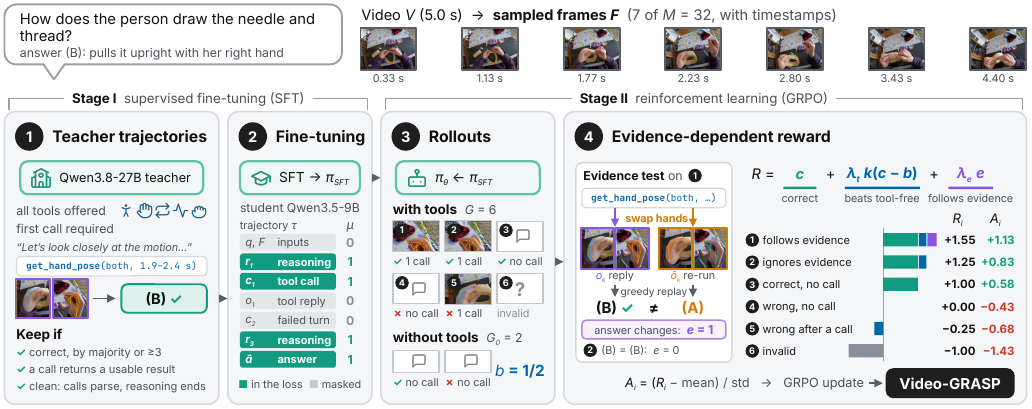}
\caption{\textbf{Overview of \method{}.} \textbf{Inference.} Given a video clip and question, \method{} dynamically composes and executes evidence queries during reasoning as needed to measure human-centric evidence related to the answer. \textbf{Training.} We collect and train on tool-use traces generated by a teacher to learn broad tool use. We then train with GRPO using a reward that encourages answer correctness, improvement over tool-free answering, and, crucially, sensitivity to changes in evidence induced by perturbing tool outputs.
}
\label{fig:method}
\end{figure*}

Our key insight is that detailed activity understanding depends on measuring question-relevant evidence, and effectively composing arguments to measure this evidence can be learned by rewarding the answer's sensitivity to evidence perturbation. We propose \textbf{\method{} (Video-\textbf{G}rounded \textbf{R}easoning over \textbf{A}ctivity--\textbf{S}pecific \textbf{P}erception)}, a tool-augmented VLM built on this insight (Fig.~\ref{fig:method}). 
Rather than acquiring additional generic scene-level perceptual cues, \method{} introduces human-centric compositional evidence tools that extract body and hand poses, joint signals, repetition counts, and hand–object contacts or focused views. Tool arguments specify the person, hand, or joint of interest, the signal (e.g., height, speed, or angle), and the temporal window.
Following SFT on tool-use trajectories produced from a teacher model, \method{} is optimized with reinforcement learning using GRPO~\cite{grpo} under a novel reward that credits tool calls by the gain over the policy's own tool-free answer on the same question and, crucially, the sensitivity of the answer to the returned evidence, measured by perturbing that evidence and verifying that the answer changes accordingly. 

Across detailed human activity benchmarks spanning body motion, repetition counting, hand--object interactions, and fine-grained action recognition~\cite{motionbench,pushupbench,handyvqa,videonet}, \method{} outperforms strong visually-grounded reasoning and tool-augmented VLMs, while also demonstrating high answer sensitivity to the evidence it requests---a key technical challenge when introducing tools that can request open-ended evidence. Our results establish composed-evidence-sensitive tool use as an effective approach to detailed human activity understanding. 

\section{Related Work}
\label{sec:related}

\paragraph{Fine-grained human activity understanding.}
Human activity benchmarks have moved from questions answerable from single frames or language priors~\cite{tvbench,tempcompass,vinoground,temporalbench} toward ones that isolate motion~\cite{motionbench,favorbench,motionblind,timeblind,whichway}, body parts and articulation~\cite{motionllm,actionart,finebench,nextmotionqa,humanmovevqa}, hand--object interaction~\cite{handyvqa,hdepic}, repetition~\cite{dwibedi2020countingtimeclassagnostic,repcount,pushupbench}, and expert activity analysis~\cite{exact}, on many of which VLMs remain well below human accuracy. Methods address this gap with denser or query-adaptive frame sampling~\cite{f16,slowfocus}, stronger visual representations~\cite{motionbench,perceptionencoder,vjepa2,trajvit,trajtok}, visual prompts or proxy tasks that highlight motion~\cite{motionsight,motionasprompt,actionart}, or rewards for reasoning grounded in timestamps, boxes, and trajectories~\cite{openo3video,videover,motiono}. These still require the VLM to read human movement from frames, which neither denser sampling nor better-grounded reasoning resolves~\cite{motionblind}. Other work has explored 3D pose as an alternate substrate for human activity understanding by consuming motion tokens~\cite{motiongpt, motiongpt2} or performing program-guided reasoning~\cite{kulal2021,imore}; however, these discard crucial scene and object context, while models that consume pose alongside frames compute it on all frames and questions regardless of question-relevance~\cite{motionllm,llamo,unipose,pivit}. \method{} instead retains frames as its primary input, and queries measurements of motion and contact only as needed.

\paragraph{Visual programs and tool-augmented reasoning.}
Visual programs answer questions by composing perception modules in code~\cite{visprog,vipergpt,codevqa}, extended to video through procedural queries, staged planning, and event graphs~\cite{proviq,morevqa,enter}, and to 3D scenes through depth and reconstruction~\cite{vadar,pyspatial,spacetools}. Other work interleaves chain-of-thought reasoning with tool calls~\cite{mmreact,sketchpad,codeact,pyvision,thyme,codedance,spatialclaw,perceptionprograms} that return generic visual or scene-level evidence such as frame crops and retrievals~\cite{deepeyes,pixelreasoner,doraemongpt,videoagentwang,videoagentfan,sage,longvt,videoo3,vital} or scene geometry~\cite{vadar,pyspatial,spatialclaw}. Closest to ours, Video-STAR~\cite{videostaragent} calls a small set of tools that output pose-overlaid frames for action recognition. In contrast, \method{} dynamically composes evidence queries that determine what to measure from an \textit{open-ended} space of tool arguments, including which actor, joint, measurement signal, and time window to examine.

\paragraph{Learning to use tools.}
Reinforcement learning for tool use typically rewards answer correctness alone~\cite{vtoolr1} or adds terms that shape how often tools are called, through bonuses for tools that are rarely used~\cite{pixelreasoner} or that accompany a correct answer~\cite{deepeyes,videostaragent}, penalties for excessive calls~\cite{pixelreasoner}, and rewards for tool outputs that contain evidence the question asks about~\cite{codev}. VisTA~\cite{vista} rewards a separate tool selector by whether its choices improve a frozen reasoner's answer over answering without tools. While these rewards suit scene-level tools that add rich perceptual evidence, they do not reward answer dependence on the tool output, even as prior work finds that tool-returned observations often do not affect the answer~\cite{illusion}. \method{} learns to compose evidence queries and rely on their output by rewarding calls that not only improve on answering without tools, but also yield answers sensitive to the returned evidence, measured by perturbing that evidence and checking that the answer changes accordingly.
\section{Method}
\label{sec:method}

We introduce \method{}, a tool-augmented reasoning model that answers questions about detailed human activity by reasoning over sampled video frames and, when a question requires it, composing and executing measurements or evidence that the frames do not make explicit. Rather than choosing among fixed features of the video, the model decides what to measure on-the-fly during reasoning. 

We first formalize the task (Sec.~\ref{sec:formulation}), describe the tools (Sec.~\ref{sec:tools}) and how the model calls them (Sec.~\ref{sec:reasoning}), and train the model in two stages: Supervised Fine-Tuning (SFT) on trajectories generated from a teacher model (Sec.~\ref{sec:sft}) followed by Reinforcement Learning (RL) with GRPO~\cite{grpo} using a reward that measures the answer's sensitivity to the requested evidence (Sec.~\ref{sec:rl}).

\subsection{Problem Formulation}
\label{sec:formulation}

Let $V$ be a video of duration $D$ seconds and $q$ a question about it. The model receives the question, $M=32$ uniformly sampled frames $F=\{(I_j,t_j)\}_{j=1}^{M}$, their timestamps and the duration $D$ as text, and a set of tools $\mathcal{T}$ (Sec.~\ref{sec:tools}). A response is a trajectory
\begin{equation}
\tau = \big(r_1, c_1, o_1,\, \ldots,\, r_K, c_K, o_K,\, r_{K+1}, \hat{a}\big),
\label{eq:trajectory}
\end{equation}
where $r_k$ is the model's reasoning, $c_k$ a tool call issued by the model, $o_k=\mathcal{E}(c_k; V)$ the reply returned by the tool executor $\mathcal{E}$, and $\hat{a}$ the final answer; a trajectory with $K=0$ answers from the frames alone. The policy $\pi_\theta$ generates the reasoning, calls, and final answer, while the tool replies come from the executor:
\begin{equation}
\begin{split}
\pi_\theta(\tau \mid F, q) = {} & \prod_{k=1}^{K} \pi_\theta\big(r_k, c_k \mid F, q, h_{k-1}\big)\\
& \cdot\, \pi_\theta\big(r_{K+1}, \hat{a} \mid F, q, h_{K}\big),
\end{split}
\label{eq:policy}
\end{equation}
where $h_k=(r_1,c_1,o_1,\ldots,r_k,c_k,o_k)$ is the interaction history. Each reply $o_k$ consists of a few lines of plain text and, optionally, images.

\vspace{-0.1cm}
\subsection{Measurement Tools}
\label{sec:tools}

\paragraph{Design principles.}
Existing visual tools, such as crops, retrieved clips, detections, depth, segmentation masks, and 3D reconstructions~\cite{deepeyes,longvt,vipergpt,spatialclaw,vadar}, focus on scene- or coarse-object- level descriptors. Questions about human activity instead depend on how bodies and objects move over time, composed through \textit{open-ended} attributes---e.g., which body part, which measurement signal, over which window---that  specify the exact evidence needed to answer. 

Our tools allow the model to define the measurement itself, following three principles. First, they are \emph{primitives}: they measure body signals rather than recognize named actions. To count repetitions of an exercise, for example, the model must determine that the height of the right wrist should be examined over a certain time window. Second, replies are \emph{interpretable}: each tool returns the measurement in a few lines of text and images where applicable. Third, the evidence is accompanied with an estimate of its \emph{reliability}: replies state when evidence is unreliable or missing, so that the model can weigh its reliance on it accordingly.

\begin{figure}[t]
\centering
\includegraphics[width=\columnwidth]{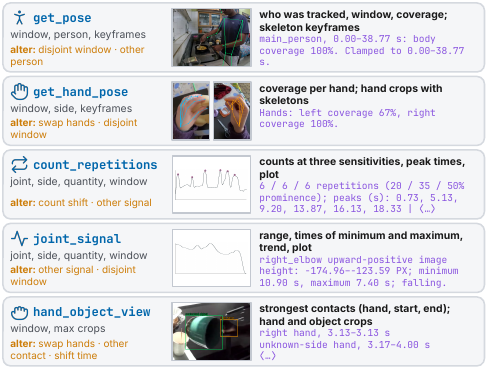}
\caption{\textbf{Activity-centric tools.} We consider a broad family of human-centric evidence spanning body pose, motion of objects and people, and person-object interactions. At inference time, the model composes question-specific evidence queries by selecting tool arguments from a combinatorial space.
Tool-specific perturbations (orange) are used to measure answer sensitivity during RL (Sec.~\ref{sec:dependence}). Full tool descriptions in Supp.}
\label{fig:tools}
\end{figure}

\paragraph{Tools and their outputs.}

Fig.~\ref{fig:tools} shows the families of measurement primitives available to the model. Rather than selecting from predefined evidence queries, the model dynamically composes question-specific measurements through each tool's arguments.
 \texttt{get\_pose} and \texttt{get\_hand\_pose} estimate the pose of a requested person or hand over a time window, and return the window's coverage as text together with up to four keyframes evenly spaced in the window, with pose skeletons drawn on them. \texttt{count\_repetitions} and \texttt{joint\_signal} allow the model to specify the joint, body side, measurement signal (height, speed, or angle), and time window. Additionally, these tools return a plot of the signal and, as text, report the number of extrema at three sensitivity levels along with their timestamps. \texttt{hand\_object\_view} returns, as text, which hand contacts an object and when each contact begins and ends, together with up to three crops of the hand and object. See~Sec.~\ref{sec:implementation} for details on extraction, and see Supp. for full tool definitions and outputs.

\subsection{Interaction Protocol}
\label{sec:reasoning}

Tools are offered and called through the backbone's native tool-calling format~\cite{qwen35}: tool definitions are passed in the request, and replies are returned as tool messages. The model reasons in its native thinking mode before each call. Following prior tool-use agents trained with small interaction budgets~\cite{minio3}, we allow at most four interaction turns per question, with the fourth reserved for the final answer.

\subsection{Stage I: SFT on Teacher Trajectories}
\label{sec:sft}

\paragraph{Teacher trajectories.}
We generate training trajectories with a larger model from the same family (namely Qwen3.8-27B~\cite{qwen38}), using the same system instruction, interaction budget, and default thinking setting. For each question, the teacher is offered the full family of tools. We observe the teacher rarely calls tools unprompted; to address this, we enforce its first interaction turn must call a tool, and later turns may either call tools or answer. To improve diversity of traces, we use several different approaches to elicit the first call: 1) the teacher must call some tool, reflecting its own tool choice 2) it must call a specified tool, fixed per source dataset 3) a one-line hint, \texttt{``Check the key answerable moment with an appropriate tool,''} is added before the first turn, and is removed from the training sequences. Retained trajectories are split roughly evenly among the three approaches (33.9\%, 32.7\%, and 33.4\%; see supplementary material for details). 

\paragraph{Acceptance criteria.}
A trajectory is retained if it passes all the following conditions: (i) it ends in a parseable, correct answer; (ii) the correct answer is given by a strict majority of trajectories sampled for that question, or when no answer has a majority, by at least three of them; (iii) at least one tool call successfully returns a result (a measurement or annotated image) rather than an error or missing-evidence reply; and (iv) it is \emph{clean}: every tool call successfully parses, the model reasons for at least 50 tokens during the first interaction turn before its first tool call, and reasoning completes within the given token budget (see Sec.~\ref{sec:implementation}). We retain at most six trajectories per question for training---at most two trajectories are kept per question under each of the three conditions described earlier. Of note, trajectories are not filtered by whether the answer depends on the evidence returned by the tools at this stage; evidence-dependence is rewarded in Stage II (Sec.~\ref{sec:rl}).

\paragraph{Objective.}
Given $y_i$ the tokens of a training sequence, we perform supervised fine-tuning (SFT) with the objective
\begin{equation}
\mathcal{L}_{\text{SFT}} = -\frac{1}{\sum_i \mu_i}\sum_{i} \mu_i \log \pi_\theta\big(y_i \mid F, q, y_{<i}\big),
\label{eq:sft}
\end{equation}
where $\mu_i=1$ for tokens the model generates in its own turns, namely its reasoning, its tool calls and their arguments, and its answer, and $\mu_i=0$ for the system instruction, the question, the frames, and every tool reply, including returned images. A turn whose tool call failed is masked entirely, with $\mu_i=0$ for all of its tokens, so that the model does not learn the failed call; the model still learns from later turns, as every retained trajectory includes at least one call with a usable result.

\subsection{Stage II: Reinforcement Learning}
\label{sec:rl}

\paragraph{Rollouts and objective.}
Starting from the fine-tuned model, we apply Group Relative Policy Optimization (GRPO)~\cite{grpo} with multi-turn rollouts. For each training question, the policy samples $G=6$ trajectories with tools offered, which are trained on, and $G_0=2$ trajectories without tools, which receive no loss and serve only to estimate how well the model answers the question without tools. Advantages are computed within the group of trajectories with tools from their rewards $R_i$ (Eq.~\eqref{eq:reward}),
\begin{equation}
A_i = \frac{R_i - \operatorname{mean}(R_{1:G})}{\operatorname{std}(R_{1:G}) + \delta},
\label{eq:advantage}
\end{equation}
with $\delta=10^{-4}$,
and the policy maximizes
\begin{equation}
\begin{split}
\mathcal{J}(\theta) &= \mathbb{E}\Big[\tfrac{1}{G}\sum_{i=1}^{G}\tfrac{1}{|\mathcal{M}_i|}\sum_{t\in\mathcal{M}_i} w_{i,t}\,\big(\ell_{i,t}(\theta) - \beta_{\text{KL}}\,d_{i,t}(\theta)\big)\Big],\\
\ell_{i,t}(\theta) &= \min\!\big(\varrho_{i,t}A_i,\;\operatorname{clip}(\varrho_{i,t},1\!-\!\varepsilon,1\!+\!\varepsilon)A_i\big),\\
d_{i,t}(\theta) &= \tfrac{\pi_{\text{ref}}}{\pi_\theta} - \log\tfrac{\pi_{\text{ref}}}{\pi_\theta} - 1,
\end{split}
\label{eq:grpo}
\end{equation}
where $\varrho_{i,t}$ is the ratio of the current to the previous policy's probability of token $t$, $\mathcal{M}_i$ contains the tokens the policy generated in trajectory $i$, excluding tool replies, and $d_{i,t}$ is the per-token estimate of $\mathbb{D}_{\text{KL}}[\pi_\theta\Vert\pi_{\text{ref}}]$ on the sampled token, with $\pi_{\text{ref}}$ the fine-tuned model, $\beta_{\text{KL}}=0.02$ and $\varepsilon=0.2$. Rollouts are generated by a separate inference engine; the trainer recomputes the previous policy's probability of each sampled token, and $w_{i,t}$, the ratio of the trainer's recomputed probability to the inference engine's probability of that token, truncated at two, corrects the remaining difference~\cite{tis}.

\paragraph{Evidence perturbations.}
\label{sec:dependence}
A correct answer accompanied by a tool call does not imply that the answer depends on the call's evidence. Following counterfactual tests of reasoning faithfulness~\cite{lanham2023faithfulness,paul2024making} and of visual tool use~\cite{illusion}, we measure the effect of altering the evidence returned by a tool call on the answer. We define a set of perturbations per tool (Fig.~\ref{fig:tools}). For example, a call to \texttt{get\_pose} or \texttt{get\_hand\_pose} can be perturbed by specifying a different, disjoint window of equal length, or a different actor or hand respectively; \texttt{count\_repetitions} or \texttt{joint\_signal} can be perturbed by specifying a different joint to inspect or signal to measure. Each perturbation changes the call's arguments, and the tool re-executes the reply with the new arguments; reply text is never edited directly. We regenerate the answer greedily from the original and from the altered history and compare the two; regenerated answers receive no loss. See Supp. for further details.

\begin{table*}[t]
\renewcommand{\arraystretch}{1.1}
\centering
\huge
\setlength{\tabcolsep}{6pt}
\resizebox{1.0\textwidth}{!}{%
\begin{tabular}{@{}llccccccccccc@{}}
\toprule
 & & \multicolumn{2}{c}{\textit{Body motion}} & \multicolumn{2}{c}{\textit{Counting}} & \multicolumn{6}{c}{\textit{Hand--object}} & \textit{Recog.} \\
\cmidrule(lr){3-4}\cmidrule(lr){5-6}\cmidrule(lr){7-12}\cmidrule(lr){13-13}
 & & \multicolumn{2}{c}{MotionBench} & Pushup & Rep & \multicolumn{6}{c}{HanDyVQA} & Video \\
Method & Input & AO & RC & Bench & Count-A & Act. & Loc. & Part & Proc. & State & \textbf{Avg} & Net \\
\midrule
\multicolumn{13}{@{}l}{\textit{Video-only VLMs}} \\
\hspace{0.9em}Qwen2.5-VL-7B~\cite{qwen25vl} & F & 43.0 & 31.8 & 11.9 & 13.8 & 54.8 & 51.7 & 48.2 & 53.0 & 58.0 & 53.2 & 44.0 \\
\hspace{0.9em}InternVL3-8B~\cite{internvl3} & F & 40.7 & 33.0 & 11.8 & 21.7 & 57.9 & 56.0 & 50.6 & 53.7 & 58.8 & 55.4 & 43.6 \\
\hspace{0.9em}Qwen3-VL-8B~\cite{qwen3vl} & F & 46.1 & 34.8 & 19.8 & 29.0 & \hc{16}{70.8} & 56.6 & 57.2 & 67.1 & 67.5 & 63.8 & 46.8 \\
\hspace{0.9em}Qwen3.5-9B~\cite{qwen35} (base) & F & 46.2 & 34.0 & 18.1 & \hc{16}{32.9} & 68.3 & \hc{16}{57.4} & \hc{16}{65.2} & \hc{16}{71.4} & \hc{16}{68.8} & \hc{16}{66.2} & \hc{16}{49.4} \\
\multicolumn{13}{@{}l}{\textit{Grounded video reasoning}} \\
\hspace{0.9em}Motion-o-7B~\cite{motiono} & F & 42.2 & 31.3 & 11.5 & 13.2 & 53.9 & 49.0 & 48.4 & 51.9 & 56.6 & 51.9 & 44.1 \\
\hspace{0.9em}Open-o3 Video-8B~\cite{openo3video} & F & \hc{45}{\textbf{47.4}} & \hc{16}{35.5} & \hc{16}{20.7} & 21.7 & 62.9 & 54.6 & 58.6 & 60.3 & 58.9 & 59.1 & 45.1 \\
\multicolumn{13}{@{}l}{\textit{Tool-augmented agents}} \\
\hspace{0.9em}Video-STAR-7B~\cite{videostaragent} & F+T & 29.1 & 26.3 & 3.5 & 19.7 & 37.7 & 32.5 & 36.4 & 38.8 & 42.9 & 37.7 & 34.4 \\
\hspace{0.9em}PyVision-RL-7B~\cite{pyvision} & F+T & 37.4 & 25.5 & 10.6 & 23.7 & 41.3 & 36.9 & 39.9 & 43.6 & 47.7 & 41.9 & 37.0 \\
\midrule
\multicolumn{13}{@{}l}{\textit{Ours (Qwen3.5-9B)}} \\
\hspace{0.9em} (a) Base + tools (zero-shot) & F+T & 44.1 & 31.5 & 28.2 & 9.9 & 72.3 & 59.2 & 62.8 & 70.4 & 68.7 & 66.7 & 47.3 \\
\hspace{0.9em}\method{} (SFT) & F+T & 41.0 & 29.0 & 41.0 & 31.7 & 74.9 & 63.2 & 64.0 & 72.4 & 70.0 & 68.9 & 48.6 \\
\hspace{0.9em}\textbf{\method{} (SFT+RL)} & F+T & \hc{16}{47.0\se{0.8}} & \hc{45}{\textbf{37.3}\se{0.7}} & \hc{45}{\textbf{43.2}\se{0.6}} & \hc{45}{\textbf{34.0}\se{0.8}} & \hc{45}{\textbf{77.8}\se{0.8}} & \hc{45}{\textbf{66.5}\se{0.7}} & \hc{45}{\textbf{65.9}\se{0.7}} & \hc{45}{\textbf{73.8}\se{0.8}} & \hc{45}{\textbf{70.9}\se{0.8}} & \hc{45}{\textbf{71.0}\se{0.8}} & \hc{45}{\textbf{51.8}\se{0.8}} \\
\bottomrule
\end{tabular}}
\caption{\textbf{Main results.} Accuracy (\%), or off-by-one accuracy for PushupBench and RepCount-A. F=frames, T=tools. Best results are shown in dark, second best in light. \method{} strongly outperforms baselines and its base model across diverse human-activity benchmarks. For \method{} (SFT+RL), we report mean over three seeds with standard error in small font.}
\label{tab:main}
\end{table*}

\paragraph{Reward.}
For trajectory $i$, let $\nu_i\in\{0,1\}$ indicate a valid trajectory---every call names an offered tool and the final answer is parsable---$c_i\in\{0,1\}$ a correct answer, and $k_i\in\{0,1\}$ at least one executed call. With
\begin{equation}
b = \frac{1}{G_0}\sum_{j=1}^{G_0} c^{\varnothing}_j
\label{eq:baseline}
\end{equation}
the accuracy of the question's tool-free trajectories, we formulate a reward
\begin{equation}
\begin{split}
R_i &= \begin{cases} -1, & \nu_i = 0,\\ \tilde{R}_i, & \text{otherwise},\end{cases}\\
\tilde{R}_i &= c_i + \lambda_{\mathrm{t}}\, k_i\,(c_i - b) + \lambda_{\mathrm{e}}\, e_i\\
&\quad
\end{split}
\label{eq:reward}
\end{equation}
with reward weights $\lambda_{\mathrm{t}}$ and $\lambda_{\mathrm{e}}$. The \emph{tool term} $k_i(c_i-b)$ credits tool use by how much it raises accuracy above the model's own tool-free accuracy on the question: a trajectory that calls a tool is rewarded for a correct answer on a question the model misses without tools, and penalized for a wrong answer on a question it answers correctly without them. The \emph{evidence term} $e_i\in\{0,1\}$ checks that the answer depends on its evidence. For trajectories with a call that returned a result, we apply one randomly chosen perturbation to the last such call (Sec.~\ref{sec:dependence}) and regenerate the answer greedily from the original and from the altered replies; the policy receives reward $e_i=1$ if the original trajectory answered correctly and the two regenerated answers differ---implying that the answer was dependent on that compositional evidence. All other trajectories receive $e_i=0$.

At inference, \method{} uses the same tools, system instruction, and interaction turn limit as in training, with no enforced tool calling. 

Overall, our two-stage training procedure teaches the model to compose evidence requests that provide question-relevant evidence, while also rewarding behavior that relies on this evidence to answer when available.

\section{Experiments}
\label{sec:experiments}

We first present the experimental setup, followed by results.
 
\subsection{Benchmarks and Training Data}
\label{sec:datasets}

\paragraph{Evaluation benchmarks.}
We evaluate on benchmarks covering diverse aspects of human activity (Tab.~\ref{tab:main}). \emph{Body motion}: \textbf{MotionBench}~\cite{motionbench} (dev split), on its action-order and repetition-count categories which concern the temporal structure of a performer's movement. \emph{Repetition counting}: covering how many times an action recurs, \textbf{PushupBench}~\cite{pushupbench} and \textbf{RepCount-A}~\cite{repcount}. \emph{Hand--object interaction}: \textbf{HanDyVQA}~\cite{handyvqa}, covering hand actions, locations, object parts, processes, and states. \emph{Fine-grained action recognition}: \textbf{VideoNet}~\cite{videonet}, which covers domain-specific actions across diverse domains.

\paragraph{Training data.}
Teacher trajectories (Sec.~\ref{sec:sft}) are generated from the training splits of HanDyVQA, RepCount-A, Countix~\cite{countix}, and VideoNet. RepCount-A and Countix annotate each video with a repetition count. To match the multiple-choice format of the other sources and to support evidence perturbation, counting clips are converted to four-option questions whose options are the four consecutive integers in the fixed-width bucket $\{4\lfloor c/4\rfloor,\dots,4\lfloor c/4\rfloor+3\}$ containing the true count $c$, presented in a random order.  After filtering by our acceptance criteria, the fine-tuning set contains 5,974 high-quality trajectories, all of which call at least one tool. See Supp. for a breakdown of traces by source. 

\paragraph{Metrics.}
We follow each benchmark's evaluation protocol. Multiple-choice benchmarks report accuracy, the fraction of questions answered with the correct option. Counting question categories report standard off-by-one (OBO) accuracy~\cite{repcount, countix}, the fraction of predicted counts within one of the true count. Unparseable responses are treated as incorrect.

\paragraph{Baselines.}
\label{sec:baselines}
We compare against recent models in three categories. \emph{Video-only VLMs} answer from sampled frames without tools: Qwen2.5-VL-7B~\cite{qwen25vl}, InternVL3-8B~\cite{internvl3}, Qwen3-VL-8B~\cite{qwen3vl}, and our base model, Qwen3.5-9B~\cite{qwen35}. \emph{Grounded video reasoning} models, Motion-o~\cite{motiono} and Open-o3 Video~\cite{openo3video}, ground their reasoning in trajectories, timestamps, and boxes. \emph{Tool-augmented agents} include Video-STAR~\cite{videostaragent}, the closest prior work, which calls pose estimation and person detection, and PyVision-RL~\cite{pyvision}, which composes general-purpose tools in code. We also evaluate our base model given our tools and their descriptions, without training, to measure zero-shot capability; see Supp. for the full prompt. We use the released inference settings for each baseline.

\begin{figure*}[t]
\centering
\includegraphics[width=\textwidth]{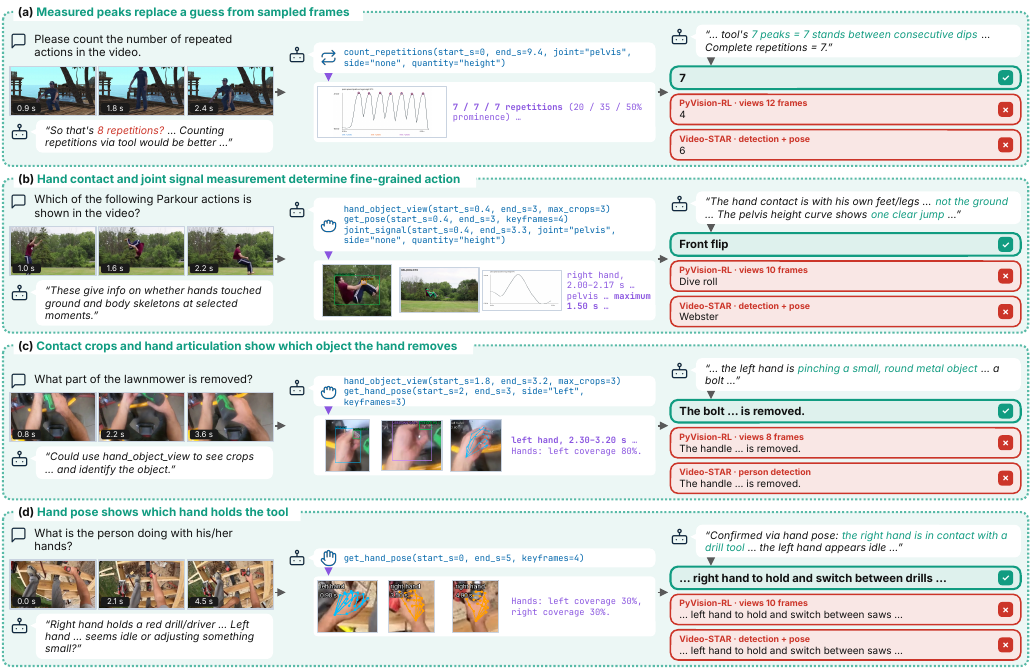}
\caption{\textbf{\method{} relies on measurements when visual reasoning is unreliable.} (a)  On a repetition counting question, PyVision-RL inspects frames, and  Video-STAR runs person detection and pose estimation, yet both produce an incorrect count. \method{} initially guesses from frames, before identifying pelvis height over the window as a more reliable proxy for counting squats, and composes the evidence request to measure the number of peaks. (b) \method{} examines pelvis height and hand contact to determine that one jump is performed where the legs are grabbed, narrowing down to the correct answer. (c) \method{} composes the correct temporal window, and hand to inspect in order to resolve a question about an object interaction allowing it to determine the correct item being removed. (d) \method{} examines the articulation of both hands to determine which hand is grasping the tool.}
\label{fig:qualitative}
\end{figure*}

\paragraph{Implementation details.}
\label{sec:implementation}
Body pose, hand pose, and hand--object contacts are estimated with GVHMR~\cite{gvhmr}, WiLoR~\cite{wilor}, and HOI-DETR~\cite{hoidetr} once per clip and cached for efficiency and reproducibility. We adapt Qwen3.5-9B~\cite{qwen35} as our base and train using LoRA~\cite{lora} with rank-64 on the language model, keeping the vision encoder frozen. Fine-tuning runs with learning rate $10^{-4}$, a cosine schedule, and an effective batch of 64 sequences, using ms-swift~\cite{swift}. GRPO uses $G=6$ rollouts per question with a learning rate of $2.5\times10^{-6}$, using reward weights $\lambda_{\mathrm{t}}=0.5$ and $\lambda_{\mathrm{e}}=0.3$. All models are served with vLLM~\cite{vllm} and sample at temperature 1 with top-$p$ 0.95. Training and evaluation use NVIDIA GH200 GPUs. See Supp.~for details.

\subsection{Results}
\label{sec:main_results}

Next we present our experimental findings.

\begin{figure}[t]
\centering
\includegraphics[width=\columnwidth]{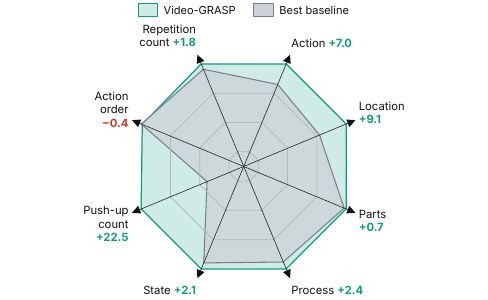}
\caption{\textbf{\method{} performs strongly across broad domains of detailed human activity.} We break down performance using question-type tags from benchmarks where available. Across diverse question types, \method{} outperforms the state-of-the-art, including on actions unobserved during training such as counting pushups.}
\label{fig:gain}
\end{figure}

\paragraph{Composed evidence helps across diverse question types.}
Tab.~\ref{tab:main} reports accuracy by benchmark against all baselines. \method{} outperforms the state-of-the-art across broad domains of detailed human activity understanding.  On HanDyVQA, \method{} achieves particularly large gains across all question categories (Fig.~\ref{fig:gain}). Counting repetitions of an action in particular requires recovering repetitions that fall between sampled frames, and \method{} strongly outperforms state-of-the-art methods on repetition counting questions across datasets, including on benchmarks with no training split: PushupBench and MotionBench. This strong generalization ability extends to action ordering questions from MotionBench, a body-motion centric benchmark, where we are competitive with the state-of-the-art baseline explicitly trained for grounding video reasoning in trajectories, Open-o3 Video.

\textbf{Existing tool-use methods are poorly suited for detailed human activity understanding.} Across benchmarks, state-of-the-art tool-augmented methods strongly underperform video-only VLMs that rely on strictly frame-level evidence, despite access to rich perceptual tools that call person detection, pose estimation, or execute arbitrary code over frames. Their tools return static snapshots from which the model must still infer motion and contact, supporting our premise that tools largely designed for general event-level video understanding perform poorly on detailed human activity understanding. However, simply providing tools that explicitly capture motion and human-centric evidence in-context alone is insufficient to close this gap; (row (a), Base + tools) in Tab.~\ref{tab:main} supplies our activity-centric compositional tool descriptions and format in-context to our base model, and we observe a drop in performance, suggesting that access to activity-centric evidence is not enough to learn how to properly compose a measurement and rely on the evidence to answer.  Fine-tuning on these tools somewhat remedies this; \method{} with SFT-only achieves large gains on counting and hand--object questions, but still underperforms the base model on several benchmarks. Our proposed RL reward (last row) unlocks significant performance gains over the fine-tuned model across benchmarks.

\begin{figure}[t]
\centering
\includegraphics[width=\columnwidth]{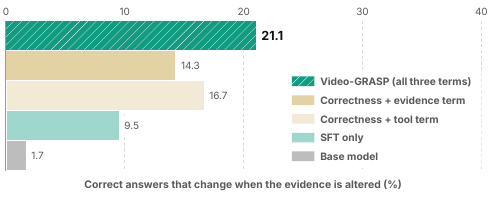}
\caption{\textbf{Answer sensitivity to requested evidence under reward variants.} We report the fraction of correct answers that change when the evidence behind a tool call is perturbed (Sec.~\ref{sec:rl}) on a representative set of correctly answered tool-use traces sampled from the evaluation benchmarks. Fine-tuning on tool-use trajectories improves answer sensitivity above our untrained base model equipped with tools (gray). RL training with rewards for correct answers and gain over no-tool responses (tool term) further improves answer sensitivity (light brown); adding our \textit{evidence term} (dark green) yields the highest answer sensitivity.}
\label{fig:reliance}
\end{figure}

\textbf{Evidence sensitivity analysis.}
We apply our evidence perturbations (Sec.~\ref{sec:dependence}) to a random subset of correctly answered evaluation trajectories ($n=530$), sampled in proportion to benchmark size, and report \emph{answer sensitivity}: the fraction whose answer becomes wrong when the evidence is perturbed (Fig.~\ref{fig:reliance}). The base model with tools exhibits the lowest sensitivity; its answers rarely depend on what the tools return. Fine-tuning raises sensitivity (light green), and reinforcement learning raises it further. In particular, rewarding correctness and gain over tool-free answers (light brown) leads to a significant increase in answer sensitivity, and adding our evidence term (dark green) leads to the highest sensitivity, together with the highest accuracy (Tab.~\ref{tab:main}).

\paragraph{\method{} answers with measurements when visual estimates are unreliable.} Fig.~\ref{fig:qualitative} demonstrates composed tool-augmented reasoning against baselines on four challenging questions. While state-of-the-art tool-augmented methods use person detection, pose, and additional frames, they still answer incorrectly when frame-level visual information is unreliable. \method{} identifies the measurements the question depends on, composes an evidence query to compute it, and answers from the returned evidence rather than from its own visual estimate, which is the behavior our evidence term rewards (Sec.~\ref{sec:rl}).

\paragraph{Perception cost.}
We compare the cost of computing perceptual evidence over every frame with the cost of the evidence \method{} requests, where cost is measured as the duration of video each extractor must process to serve the model's calls, weighted by that extractor's compute per second of video. Across all benchmarks, \method{} incurs only 22.4\% of the cost of naively computing body pose, hand pose, and hand--object interactions over the full video, demonstrating that composing each query to request only the evidence a question needs avoids most of the perception an always-on pipeline would compute. See Supp. for details.

\section{Conclusion}
\label{sec:conclusion}

We introduce \method{}, a tool-augmented VLM for detailed human activity understanding. Rather than calling tools that return generic views of the scene, \method{} composes granular tool calls that retrieve measurements relevant to the question. We introduce a reward that credits each tool call by its effect on the answer, including the answer's sensitivity to the returned evidence. Across detailed human activity benchmarks---spanning body motion, repetition counting, hand--object interaction, and fine-grained activity recognition---we outperform state-of-the-art baselines, while also demonstrating stronger answer dependence on the evidence that the model requests, mitigating needlessly excessive and inefficient tool-calling behavior. More broadly, our results suggest that detailed human activity understanding does not depend on greater access to frames video or richer evidence, but the ability to request the right evidence and rely on it when answering the question. In the future, we plan to extend composed evidence beyond the performer to objects and scenes, toward improving general spatial understanding in VLMs.

{
    \small
    \bibliographystyle{ieeenat_fullname}
    \bibliography{main}

@String(CVPR= {IEEE Conf. Comput. Vis. Pattern Recog.})

@String(ICCV= {Int. Conf. Comput. Vis.})

@String(ICLR = {Int. Conf. Learn. Represent.})

@String(CVPR  = {CVPR})

@String(ICCV  = {ICCV})

@String(ICLR  = {ICLR})

@misc{timechat,
      title={TimeChat: A Time-sensitive Multimodal Large Language Model for Long Video Understanding}, 
      author={Shuhuai Ren and Linli Yao and Shicheng Li and Xu Sun and Lu Hou},
      year={2024},
      booktitle = {Proceedings of the IEEE/CVF Conference on Computer Vision and Pattern Recognition (CVPR)},
        year = {2024},
  	pages = {14313-14323},
  	month = {June},
  	url = {https://openaccess.thecvf.com/content/CVPR2024/papers/Ren_TimeChat_A_Time-sensitive_Multimodal_Large_Language_Model_for_Long_Video_CVPR_2024_paper.pdf},
  	archivePrefix = {arXiv},
      eprint={2312.02051},
      archivePrefix={arXiv},
      primaryClass={cs.CV},
      IGNOREurl={https://arxiv.org/abs/2312.02051}, 
}

@misc{actionart,
      title={ActionArt: Advancing Multimodal Large Models for Fine-Grained Human-Centric Video Understanding}, 
      author={Yi-Xing Peng and Qize Yang and Yu-Ming Tang and Shenghao Fu and Kun-Yu Lin and Xihan Wei and Wei-Shi Zheng},
      year={2025},
      eprint={2504.18152},
      archivePrefix={arXiv},
      primaryClass={cs.CV},
      url={https://arxiv.org/abs/2504.18152}, 
}

@inproceedings{codeact,
  author = {Wang, Xingyao and Chen, Yangyi and Yuan, Lifan and Zhang, Yizhe and Li, Yunzhu and Peng, Hao and Ji, Heng},
  title = {{Executable Code Actions Elicit Better {LLM} Agents}},
  booktitle = {Proceedings of the 41st International Conference on Machine Learning},
  year = {2024},
  IGNOREeditor = {Salakhutdinov, Ruslan and Kolter, Zico and Heller, Katherine and Weller, Adrian and Oliver, Nuria and Scarlett, Jonathan and Berkenkamp, Felix},
  IGNOREvolume = {235},
  IGNOREseries = {Proceedings of Machine Learning Research},
  pages = {50208--50232},
  publisher = {PMLR},
  IGNOREmonth = {21--27 Jul},
  url = {https://proceedings.mlr.press/v235/wang24h.html},
  eprint = {2402.01030},
  archivePrefix = {arXiv},
  primaryClass = {cs.CL},
}

@inproceedings{codedance,
  author = {Song, Qi and Li, Honglin and Yu, Yingchen and Zhou, Haoyi and Yang, Lin and Bai, Song and She, Qi and Huang, Zilong and Zhao, Yunqing},
  title = {{CodeDance: A Dynamic Tool-integrated MLLM for Executable Visual Reasoning}},
  booktitle = {Proceedings of the IEEE/CVF Conference on Computer Vision and Pattern Recognition (CVPR)},
  year = {2026},
  pages = {19186-19195},
  month = {June},
  url = {https://openaccess.thecvf.com/content/CVPR2026/html/Song_CodeDance_A_Dynamic_Tool-integrated_MLLM_for_Executable_Visual_Reasoning_CVPR_2026_paper.html},
  eprint = {2512.17312},
  archivePrefix = {arXiv},
  primaryClass = {cs.CV},
}

@inproceedings{codev,
  author = {Hou, Xinhai and Xu, Shaoyuan and Biyani, Manan and Li, Moyan and Liu, Jia and Hollon, Todd C and Wang, Bryan},
  title = {{CodeV: Code with Images for Faithful Visual Reasoning via Tool-Aware Policy Optimization}},
  booktitle = {Proceedings of the IEEE/CVF Conference on Computer Vision and Pattern Recognition (CVPR)},
  year = {2026},
  pages = {21500-21510},
  month = {June},
  url = {https://openaccess.thecvf.com/content/CVPR2026/html/Hou_CodeV_Code_with_Images_for_Faithful_Visual_Reasoning_via_Tool-Aware_CVPR_2026_paper.html},
  eprint = {2511.19661},
  archivePrefix = {arXiv},
  primaryClass = {cs.CV},
}

@misc{codevqa,
      title={Modular Visual Question Answering via Code Generation}, 
      author={Sanjay Subramanian and Medhini Narasimhan and Kushal Khangaonkar and Kevin Yang and Arsha Nagrani and Cordelia Schmid and Andy Zeng and Trevor Darrell and Dan Klein},
    booktitle = "Proceedings of the 61st Annual Meeting of the Association for Computational Linguistics (Volume 2: Short Papers)",
    month = jul,
    year = "2023",
    address = "Toronto, Canada",
    publisher = "Association for Computational Linguistics",
    url = "https://aclanthology.org/2023.acl-short.65/",
    doi = "10.18653/v1/2023.acl-short.65",
    pages = "747--761",
}

@inproceedings{deepeyes,
  author = {Zheng, Ziwei and Yang, Minghao and Hong, Jack and Zhao, Chenxiao and Xu, Guohai and Yang, Le and Shen, Chao and XingYu},
  title = {{DeepEyes: Incentivizing "Thinking with Images" via Reinforcement Learning}},
  booktitle = {International Conference on Learning Representations},
  year = {2026},
  volume = {2026},
  pages = {126775--126798},
  url = {https://proceedings.iclr.cc/paper_files/paper/2026/file/cdb347d7516d52a9280ea9d6708911f6-Paper-Conference.pdf},
  eprint = {2505.14362},
  archivePrefix = {arXiv},
  primaryClass = {cs.CV},
}

@inproceedings{doraemongpt,
  author = {Yang, Zongxin and Chen, Guikun and Li, Xiaodi and Wang, Wenguan and Yang, Yi},
  title = {{{D}oraemon{GPT}: Toward Understanding Dynamic Scenes with Large Language Models ({E}xemplified as A Video Agent)}},
  booktitle = {Proceedings of the 41st International Conference on Machine Learning},
  year = {2024},
  series = {Proceedings of Machine Learning Research},
  pages = {55976--55997},
  publisher = {PMLR},
  month = {21--27 Jul},
  url = {https://proceedings.mlr.press/v235/yang24d.html},
  eprint = {2401.08392},
  archivePrefix = {arXiv},
  primaryClass = {cs.CV},
}

@inproceedings{egoexo4d,
      title={Ego-Exo4D: Understanding Skilled Human Activity from First- and Third-Person Perspectives}, 
      author={Kristen Grauman and Andrew Westbury and Lorenzo Torresani and Kris Kitani and Jitendra Malik and Triantafyllos Afouras and Kumar Ashutosh and Vijay Baiyya and Siddhant Bansal and Bikram Boote and Eugene Byrne and Zach Chavis and Joya Chen and Feng Cheng and Fu-Jen Chu and Sean Crane and Avijit Dasgupta and Jing Dong and Maria Escobar and Cristhian Forigua and Abrham Gebreselasie and Sanjay Haresh and Jing Huang and Md Mohaiminul Islam and Suyog Jain and Rawal Khirodkar and Devansh Kukreja and Kevin J Liang and Jia-Wei Liu and Sagnik Majumder and Yongsen Mao and Miguel Martin and Effrosyni Mavroudi and Tushar Nagarajan and Francesco Ragusa and Santhosh Kumar Ramakrishnan and Luigi Seminara and Arjun Somayazulu and Yale Song and Shan Su and Zihui Xue and Edward Zhang and Jinxu Zhang and Angela Castillo and Changan Chen and Xinzhu Fu and Ryosuke Furuta and Cristina Gonzalez and Prince Gupta and Jiabo Hu and Yifei Huang and Yiming Huang and Weslie Khoo and Anush Kumar and Robert Kuo and Sach Lakhavani and Miao Liu and Mi Luo and Zhengyi Luo and Brighid Meredith and Austin Miller and Oluwatumininu Oguntola and Xiaqing Pan and Penny Peng and Shraman Pramanick and Merey Ramazanova and Fiona Ryan and Wei Shan and Kiran Somasundaram and Chenan Song and Audrey Southerland and Masatoshi Tateno and Huiyu Wang and Yuchen Wang and Takuma Yagi and Mingfei Yan and Xitong Yang and Zecheng Yu and Shengxin Cindy Zha and Chen Zhao and Ziwei Zhao and Zhifan Zhu and Jeff Zhuo and Pablo Arbelaez and Gedas Bertasius and David Crandall and Dima Damen and Jakob Engel and Giovanni Maria Farinella and Antonino Furnari and Bernard Ghanem and Judy Hoffman and C. V. Jawahar and Richard Newcombe and Hyun Soo Park and James M. Rehg and Yoichi Sato and Manolis Savva and Jianbo Shi and Mike Zheng Shou and Michael Wray},
  booktitle = {Proceedings of the IEEE/CVF Conference on Computer Vision and Pattern Recognition (CVPR)},
  year = {2024},
  pages = {19383-19400},
  month = {June},
  url = {https://openaccess.thecvf.com/content/CVPR2024/html/Grauman_Ego-Exo4D_Understanding_Skilled_Human_Activity_from_First-_and_Third-Person_Perspectives_CVPR_2024_paper.html},
  eprint = {2311.18259},
  archivePrefix = {arXiv},
  primaryClass = {cs.CV},
}

@misc{enter,
      title={ENTER: Event Based Interpretable Reasoning for VideoQA}, 
      author={Hammad Ayyubi and Junzhang Liu and Ali Asgarov and Zaber Ibn Abdul Hakim and Najibul Haque Sarker and Zhecan Wang and Chia-Wei Tang and Hani Alomari and Md. Atabuzzaman and Xudong Lin and Naveen Reddy Dyava and Shih-Fu Chang and Chris Thomas},
      year={2026},
      eprint={2501.14194},
      archivePrefix={arXiv},
      primaryClass={cs.CV},
      url={https://arxiv.org/abs/2501.14194}, 
}

@inproceedings{exact,
  author = {Yi, Han and Pan, Yulu and He, Feihong and Liu, Xinyu and Zhang, Benjamin and Oguntola, Oluwatumininu and Bertasius, Gedas},
  title = {{ExAct: A Video-Language Benchmark for Expert Action Analysis}},
  booktitle = {Advances in Neural Information Processing Systems},
  year = {2025},
  doi = {10.52202/085713-0246},
  url = {https://proceedings.neurips.cc/paper_files/paper/2025/file/0ab3ba1baa38a47a5820b01f1124b7ed-Paper-Datasets_and_Benchmarks_Track.pdf},
  eprint = {2506.06277},
  archivePrefix = {arXiv},
  primaryClass = {cs.CV},
}

@inproceedings{f16,
  author = {Li, Yixuan and Tang, Changli and Zhuang, Jimin and Yang, Yudong and Sun, Guangzhi and Li, Wei and Ma, Zejun and Zhang, Chao},
  title = {{Improving {LLM} Video Understanding with 16 Frames Per Second}},
  booktitle = {Proceedings of the 42nd International Conference on Machine Learning},
  year = {2025},
  pages = {35942--35956},
  publisher = {PMLR},
  month = {13--19 Jul},
  url = {https://proceedings.mlr.press/v267/li25cg.html},
  eprint = {2503.13956},
  archivePrefix = {arXiv},
  primaryClass = {cs.CV},
}

@inproceedings{favorbench,
  author = {Tu, Chongjun and Zhang, Lin and chen, pengtao and Ye, Peng and Zeng, Xianfang and Cheng, Wei and Yu, Gang and Chen, Tao},
  title = {{FAVOR-Bench: A Comprehensive Benchmark for Fine-Grained Video Motion Understanding}},
  booktitle = {Advances in Neural Information Processing Systems},
  year = {2025},
  doi = {10.52202/085713-4791},
  url = {https://proceedings.neurips.cc/paper_files/paper/2025/file/d2a1e47f7dc635fac77fbd6e2ec799e4-Paper-Datasets_and_Benchmarks_Track.pdf},
  eprint = {2503.14935},
  archivePrefix = {arXiv},
  primaryClass = {cs.CV},
}

@misc{finebench,
      title={FineBench: Benchmarking and Enhancing Vision-Language Models for Fine-grained Human Activity Understanding}, 
      author={Gueter Josmy Faure and Min-Hung Chen and Jia-Fong Yeh and Hung-Ting Su and Winston H. Hsu},
      year={2026},
      eprint={2605.19846},
      archivePrefix={arXiv},
      primaryClass={cs.CV},
      url={https://arxiv.org/abs/2605.19846}, 
}

@inproceedings{gvhmr, series={SA ’24},
   title={World-Grounded Human Motion Recovery via Gravity-View Coordinates},
   url={http://dx.doi.org/10.1145/3680528.3687565},
   DOI={10.1145/3680528.3687565},
   booktitle={SIGGRAPH Asia 2024 Conference Papers},
   publisher={ACM},
   author={Shen, Zehong and Pi, Huaijin and Xia, Yan and Cen, Zhi and Peng, Sida and Hu, Zechen and Bao, Hujun and Hu, Ruizhen and Zhou, Xiaowei},
   year={2024},
   month=Dec, pages={1–11},
   collection={SA ’24} }

@inproceedings{handyvqa,
  author = {Tateno, Masatoshi and Kato, Gido and Kataoka, Hirokatsu and Sato, Yoichi and Yagi, Takuma},
  title = {{HanDyVQA: A Video QA Benchmark for Fine-Grained Hand-Object Interaction Dynamics}},
  booktitle = {Proceedings of the IEEE/CVF Conference on Computer Vision and Pattern Recognition (CVPR)},
  year = {2026},
  pages = {3455-3465},
  url = {https://openaccess.thecvf.com/content/CVPR2026/html/Tateno_HanDyVQA_A_Video_QA_Benchmark_for_Fine-Grained_Hand-Object_Interaction_Dynamics_CVPR_2026_paper.html},
  eprint = {2512.00885},
  archivePrefix = {arXiv},
  primaryClass = {cs.CV},
}

@misc{humanmovevqa,
      title={HumanMoveVQA: Can Video MLLMs reason about human movement in videos?}, 
      author={Pulkit Gera and Faegheh Sardari and Asmar Nadeem and Valentina Bono and Padraig Boulton and Adrian Hilton and Armin Mustafa},
      year={2026},
      eprint={2606.27999},
      archivePrefix={arXiv},
      primaryClass={cs.CV},
      url={https://arxiv.org/abs/2606.27999}, 
}

@misc{illusion,
    title = "The Illusion of Visual Tool-Use: A Causal Audit of Thinking with Images",
  author = {Zhiheng Wang and Bo Peng and Lai Wei and Chaochao Lu},
    booktitle = "Findings of the Association for Computational Linguistics: {EMNLP} 2026",
    month = oct,
    year = "2026",
    publisher = "Association for Computational Linguistics",
    url = "https://aclanthology.org/2026.findings-emnlp.728/",
    doi = "10.18653/2026.findings-emnlp.728",
    pages = "15298--15318",
}

@inproceedings{imore,
  author = {Li, Chen and Sugandhika, Chinthani and Ee, Yeo Keat and Peh, Eric and Zhang, Hao and Yang, Hong and Rajan, Deepu and Fernando, Basura},
  title = {{IMoRe: Implicit Program-Guided Reasoning for Human Motion Q\&A}},
  booktitle = {Proceedings of the IEEE/CVF International Conference on Computer Vision (ICCV)},
  year = {2025},
  pages = {12987-12996},
  month = {October},
  url = {https://openaccess.thecvf.com/content/ICCV2025/html/Li_IMoRe_Implicit_Program-Guided_Reasoning_for_Human_Motion_QA_ICCV_2025_paper.html},
  eprint = {2508.01984},
  archivePrefix = {arXiv},
  primaryClass = {cs.CV},
}

@misc{internvl3,
      title={InternVL3: Exploring Advanced Training and Test-Time Recipes for Open-Source Multimodal Models}, 
      author={Jinguo Zhu and Weiyun Wang and Zhe Chen and Zhaoyang Liu and Shenglong Ye and Lixin Gu and Hao Tian and Yuchen Duan and Weijie Su and Jie Shao and Zhangwei Gao and Erfei Cui and Xuehui Wang and Yue Cao and Yangzhou Liu and Xingguang Wei and Hongjie Zhang and Haomin Wang and Weiye Xu and Hao Li and Jiahao Wang and Nianchen Deng and Songze Li and Yinan He and Tan Jiang and Jiapeng Luo and Yi Wang and Conghui He and Botian Shi and Xingcheng Zhang and Wenqi Shao and Junjun He and Yingtong Xiong and Wenwen Qu and Peng Sun and Penglong Jiao and Han Lv and Lijun Wu and Kaipeng Zhang and Huipeng Deng and Jiaye Ge and Kai Chen and Limin Wang and Min Dou and Lewei Lu and Xizhou Zhu and Tong Lu and Dahua Lin and Yu Qiao and Jifeng Dai and Wenhai Wang},
      year={2025},
      eprint={2504.10479},
      archivePrefix={arXiv},
      primaryClass={cs.CV},
      url={https://arxiv.org/abs/2504.10479}, 
}

@inproceedings{kulal2021,
  author = {Kulal, Sumith and Mao, Jiayuan and Aiken, Alex and Wu, Jiajun},
  title = {{Hierarchical Motion Understanding via Motion Programs}},
  booktitle = {Proceedings of the IEEE/CVF Conference on Computer Vision and Pattern Recognition (CVPR)},
  year = {2021},
  pages = {6568-6576},
  month = {June},
  url = {https://openaccess.thecvf.com/content/CVPR2021/html/Kulal_Hierarchical_Motion_Understanding_via_Motion_Programs_CVPR_2021_paper.html},
  eprint = {2104.11216},
  archivePrefix = {arXiv},
  primaryClass = {cs.CV},
}

@misc{lanham2023faithfulness,
      title={Measuring Faithfulness in Chain-of-Thought Reasoning}, 
      author={Tamera Lanham and Anna Chen and Ansh Radhakrishnan and Benoit Steiner and Carson Denison and Danny Hernandez and Dustin Li and Esin Durmus and Evan Hubinger and Jackson Kernion and Kamilė Lukošiūtė and Karina Nguyen and Newton Cheng and Nicholas Joseph and Nicholas Schiefer and Oliver Rausch and Robin Larson and Sam McCandlish and Sandipan Kundu and Saurav Kadavath and Shannon Yang and Thomas Henighan and Timothy Maxwell and Timothy Telleen-Lawton and Tristan Hume and Zac Hatfield-Dodds and Jared Kaplan and Jan Brauner and Samuel R. Bowman and Ethan Perez},
      year={2023},
      eprint={2307.13702},
      archivePrefix={arXiv},
      primaryClass={cs.AI},
      url={https://arxiv.org/abs/2307.13702}, 
}

@inproceedings{llamo,
      title={Human Motion Instruction Tuning}, 
      author={Lei Li and Sen Jia and Jianhao Wang and Zhongyu Jiang and Feng Zhou and Ju Dai and Tianfang Zhang and Zongkai Wu and Jenq-Neng Hwang},
  booktitle = {Proceedings of the IEEE/CVF Conference on Computer Vision and Pattern Recognition (CVPR)},
  year = {2025},
  pages = {17582-17591},
  month = {June},
  url = {https://openaccess.thecvf.com/content/CVPR2025/html/Li_Human_Motion_Instruction_Tuning_CVPR_2025_paper.html},
  eprint = {2411.16805},
  archivePrefix = {arXiv},
  primaryClass = {cs.AI},
}

@misc{llavavideo,
      title={LLaVA-Video: Video Instruction Tuning With Synthetic Data}, 
      author={Yuanhan Zhang and Jinming Wu and Wei Li and Bo Li and Zejun Ma and Ziwei Liu and Chunyuan Li},
      year={2025},
      eprint={2410.02713},
      archivePrefix={arXiv},
      primaryClass={cs.CV},
      url={https://arxiv.org/abs/2410.02713}, 
}

@inproceedings{longvt,
      title={LongVT: Incentivizing "Thinking with Long Videos" via Native Tool Calling}, 
      author={Zuhao Yang and Sudong Wang and Kaichen Zhang and Keming Wu and Sicong Leng and Yifan Zhang and Bo Li and Chengwei Qin and Shijian Lu and Xingxuan Li and Lidong Bing},
  booktitle = {Proceedings of the IEEE/CVF Conference on Computer Vision and Pattern Recognition (CVPR)},
  year = {2026},
  pages = {33816-33826},
  month = {June},
  url = {https://openaccess.thecvf.com/content/CVPR2026/html/Yang_LongVT_Incentivizing_Thinking_with_Long_Videos_via_Native_Tool_Calling_CVPR_2026_paper.html},
  eprint = {2511.20785},
  archivePrefix = {arXiv},
  primaryClass = {cs.CV},
}

@inproceedings{minio3,
      title={Mini-o3: Scaling Up Reasoning Patterns and Interaction Turns for Visual Search}, 
      author={Xin Lai and Junyi Li and Wei Li and Tao Liu and Tianjian Li and Hengshuang Zhao},
  booktitle = {International Conference on Learning Representations},
  year = {2026},
  volume = {2026},
  pages = {76722--76746},
  url = {https://proceedings.iclr.cc/paper_files/paper/2026/file/7c40c5050bd029a3ea7ff8b01412f735-Paper-Conference.pdf},
  eprint = {2509.07969},
  archivePrefix = {arXiv},
  primaryClass = {cs.CV},
}

@misc{mmreact,
      title={MM-REACT: Prompting ChatGPT for Multimodal Reasoning and Action}, 
      author={Zhengyuan Yang and Linjie Li and Jianfeng Wang and Kevin Lin and Ehsan Azarnasab and Faisal Ahmed and Zicheng Liu and Ce Liu and Michael Zeng and Lijuan Wang},
      year={2023},
      eprint={2303.11381},
      archivePrefix={arXiv},
      primaryClass={cs.CV},
      url={https://arxiv.org/abs/2303.11381}, 
}

@inproceedings{morevqa,
      title={MoReVQA: Exploring Modular Reasoning Models for Video Question Answering}, 
      author={Juhong Min and Shyamal Buch and Arsha Nagrani and Minsu Cho and Cordelia Schmid},
  booktitle = {Proceedings of the IEEE/CVF Conference on Computer Vision and Pattern Recognition (CVPR)},
  year = {2024},
  pages = {13235-13245},
  month = {June},
  url = {https://openaccess.thecvf.com/content/CVPR2024/html/Min_MoReVQA_Exploring_Modular_Reasoning_Models_for_Video_Question_Answering_CVPR_2024_paper.html},
  eprint = {2404.06511},
  archivePrefix = {arXiv},
  primaryClass = {cs.CV}, 
}

@misc{motionasprompt,
      title={Motion-as-Prompt: Enhancing Motion Reasoning in Multimodal Large Language Models via Motion-Guided Cross-Frame Visual Prompting}, 
      author={Xikai Sun and Kebin Liu and Haotian Wang and Li Liu and Xu Wang and Yunhao Liu},
      year={2026},
      eprint={2608.11655},
      archivePrefix={arXiv},
      primaryClass={cs.CV},
      url={https://arxiv.org/abs/2608.11655}, 
}

@inproceedings{motionbench,
      title={MotionBench: Benchmarking and Improving Fine-grained Video Motion Understanding for Vision Language Models}, 
      author={Wenyi Hong and Yean Cheng and Zhuoyi Yang and Weihan Wang and Lefan Wang and Xiaotao Gu and Shiyu Huang and Yuxiao Dong and Jie Tang},
  booktitle = {Proceedings of the IEEE/CVF Conference on Computer Vision and Pattern Recognition (CVPR)},
  year = {2025},
  pages = {8450-8460},
  month = {June},
  url = {https://openaccess.thecvf.com/content/CVPR2025/html/Hong_MotionBench_Benchmarking_and_Improving_Fine-grained_Video_Motion_Understanding_for_Vision_CVPR_2025_paper.html},
  eprint = {2501.02955},
  archivePrefix = {arXiv},
  primaryClass = {cs.CV},
}

@misc{motionblind,
      title={MotionBlind: Probing the Illusion of Motion Understanding in Video-LLMs}, 
      author={Dhairya Bhatia and Bishoy Galoaa and Oliver Fritsche and Shahid Kamal and Muhammad Obaidullah Abdul Salam and Umer Saleem and Om Rastogi and Frania Felix Chettiar and Nesli Erdogmus and Sarah Ostadabbas},
      year={2026},
      eprint={2609.09528},
      archivePrefix={arXiv},
      primaryClass={cs.CV},
      url={https://arxiv.org/abs/2609.09528}, 
}

@inproceedings{motiongpt,
      title={MotionGPT: Human Motion as a Foreign Language}, 
      author={Biao Jiang and Xin Chen and Wen Liu and Jingyi Yu and Gang Yu and Tao Chen},
  booktitle = {Advances in Neural Information Processing Systems},
  year = {2023},
  volume = {36},
  pages = {20067--20079},
  doi = {10.52202/075280-0880},
  url = {https://proceedings.neurips.cc/paper_files/paper/2023/file/3fbf0c1ea0716c03dea93bb6be78dd6f-Paper-Conference.pdf},
  eprint = {2306.14795},
  archivePrefix = {arXiv},
  primaryClass = {cs.CV},
}

@misc{motiongpt2,
      title={MotionGPT-2: A General-Purpose Motion-Language Model for Motion Generation and Understanding}, 
      author={Yuan Wang and Di Huang and Yaqi Zhang and Wanli Ouyang and Jile Jiao and Xuetao Feng and Dan Xu and Shixiang Tang},
      year={2026},
      eprint={2410.21747},
      archivePrefix={arXiv},
      primaryClass={cs.CV},
      url={https://arxiv.org/abs/2410.21747}, 
}

@misc{motionllm,
      title={MotionLLM: Understanding Human Behaviors from Human Motions and Videos}, 
      author={Ling-Hao Chen and Shunlin Lu and Ailing Zeng and Hao Zhang and Benyou Wang and Ruimao Zhang and Lei Zhang},
      year={2024},
      eprint={2405.20340},
      archivePrefix={arXiv},
      primaryClass={cs.CV},
      url={https://arxiv.org/abs/2405.20340}, 
}

@misc{motiono,
      title={Motion-o: Trajectory-Grounded Video Reasoning}, 
      author={Bishoy Galoaa and Shayda Moezzi and Xiangyu Bai and Sarah Ostadabbas},
      year={2026},
      eprint={2603.18856},
      archivePrefix={arXiv},
      primaryClass={cs.CV},
      url={https://arxiv.org/abs/2603.18856}, 
}

@inproceedings{motionsight,
      title={MotionSight: Boosting Fine-Grained Motion Understanding in Multimodal LLMs}, 
      author={Yipeng Du and Tiehan Fan and Kepan Nan and Rui Xie and Penghao Zhou and Xiang Li and Jian Yang and Zhenheng Yang and Ying Tai},
  booktitle = {International Conference on Learning Representations},
  year = {2026},
  editor = {C. Vondrick and B. Hariharan and C. Raffel and L. Pinto and D. Yang and A. Faust},
  volume = {2026},
  pages = {1423--1447},
  url = {https://proceedings.iclr.cc/paper_files/paper/2026/file/034d7bfeace2a9a258648b16fc626298-Paper-Conference.pdf},
  eprint = {2506.01674},
  archivePrefix = {arXiv},
  primaryClass = {cs.CV},
}

@misc{nextmotionqa,
      title={NextMotionQA: Benchmarking and Judging Human Motion Understanding with Vision-Language Models}, 
      author={Yong Cao and Chuqiao Li and Xianghui Xie and Gerard Pons-Moll and Andreas Geiger},
      year={2026},
      eprint={2606.04773},
      archivePrefix={arXiv},
      primaryClass={cs.CV},
      url={https://arxiv.org/abs/2606.04773}, 
}

@misc{openo3video,
      title={Open-o3-Video: Grounded Video Reasoning with Explicit Spatio-Temporal Evidence}, 
      author={Jiahao Meng and Xiangtai Li and Haochen Wang and Yue Tan and Tao Zhang and Lingdong Kong and Yunhai Tong and Anran Wang and Zhiyang Teng and Yujing Wang and Zhuochen Wang},
      year={2026},
      eprint={2510.20579},
      archivePrefix={arXiv},
      primaryClass={cs.CV},
      url={https://arxiv.org/abs/2510.20579}, 
}

@misc{paul2024making,
      title={Making Reasoning Matter: Measuring and Improving Faithfulness of Chain-of-Thought Reasoning}, 
      author={Debjit Paul and Robert West and Antoine Bosselut and Boi Faltings},
      year={2024},
      eprint={2402.13950},
      archivePrefix={arXiv},
      primaryClass={cs.CL},
      url={https://arxiv.org/abs/2402.13950}, 
}

@misc{perceptionencoder,
      title={Perception Encoder: The best visual embeddings are not at the output of the network}, 
      author={Daniel Bolya and Po-Yao Huang and Peize Sun and Jang Hyun Cho and Andrea Madotto and Chen Wei and Tengyu Ma and Jiale Zhi and Jathushan Rajasegaran and Hanoona Rasheed and Junke Wang and Marco Monteiro and Hu Xu and Shiyu Dong and Nikhila Ravi and Daniel Li and Piotr Dollár and Christoph Feichtenhofer},
      year={2025},
      eprint={2504.13181},
      archivePrefix={arXiv},
      primaryClass={cs.CV},
      url={https://arxiv.org/abs/2504.13181}, 
}

@misc{perceptionprograms,
      title={Don't Show Pixels, Show Cues: Unlocking Visual Tool Reasoning in Language Models via Perception Programs}, 
      author={Muhammad Kamran Janjua and Hugo Silva and Di Niu and Bahador Rashidi},
      year={2026},
      eprint={2604.12896},
      archivePrefix={arXiv},
      primaryClass={cs.CV},
      url={https://arxiv.org/abs/2604.12896}, 
}

@misc{pivit,
      title={Just Add $\pi$! Pose Induced Video Transformers for Understanding Activities of Daily Living}, 
      author={Dominick Reilly and Srijan Das},
      year={2023},
      eprint={2311.18840},
      archivePrefix={arXiv},
      primaryClass={cs.CV},
      url={https://arxiv.org/abs/2311.18840}, 
}

@misc{pixelreasoner,
      title={Pixel Reasoner: Incentivizing Pixel-Space Reasoning with Curiosity-Driven Reinforcement Learning}, 
      author={Haozhe Wang and Alex Su and Weiming Ren and Fangzhen Lin and Wenhu Chen},
      year={2025},
      eprint={2505.15966},
      archivePrefix={arXiv},
      primaryClass={cs.CV},
      url={https://arxiv.org/abs/2505.15966}, 
}

@misc{proviq,
      title={Zero-Shot Video Question Answering with Procedural Programs}, 
      author={Rohan Choudhury and Koichiro Niinuma and Kris M. Kitani and László A. Jeni},
      year={2023},
      eprint={2312.00937},
      archivePrefix={arXiv},
      primaryClass={cs.CV},
      url={https://arxiv.org/abs/2312.00937}, 
}

@misc{pyspatial,
      title={pySpatial: Generating 3D Visual Programs for Zero-Shot Spatial Reasoning}, 
      author={Zhanpeng Luo and Ce Zhang and Silong Yong and Cunxi Dai and Qianwei Wang and Haoxi Ran and Guanya Shi and Katia Sycara and Yaqi Xie},
      year={2026},
      eprint={2603.00905},
      archivePrefix={arXiv},
      primaryClass={cs.CV},
      url={https://arxiv.org/abs/2603.00905}, 
}

@misc{pyvision,
      title={PyVision: Agentic Vision with Dynamic Tooling}, 
      author={Shitian Zhao and Haoquan Zhang and Shaoheng Lin and Ming Li and Qilong Wu and Kaipeng Zhang and Chen Wei},
      year={2025},
      eprint={2507.07998},
      archivePrefix={arXiv},
      primaryClass={cs.CL},
      url={https://arxiv.org/abs/2507.07998}, 
}

@misc{qwen25vl,
      title={Qwen2.5-VL Technical Report}, 
      author={Shuai Bai and Keqin Chen and Xuejing Liu and Jialin Wang and Wenbin Ge and Sibo Song and Kai Dang and Peng Wang and Shijie Wang and Jun Tang and Humen Zhong and Yuanzhi Zhu and Mingkun Yang and Zhaohai Li and Jianqiang Wan and Pengfei Wang and Wei Ding and Zheren Fu and Yiheng Xu and Jiabo Ye and Xi Zhang and Tianbao Xie and Zesen Cheng and Hang Zhang and Zhibo Yang and Haiyang Xu and Junyang Lin},
      year={2025},
      eprint={2502.13923},
      archivePrefix={arXiv},
      primaryClass={cs.CV},
      url={https://arxiv.org/abs/2502.13923}, 
}

@misc{qwen3vl,
      title={Qwen3-VL Technical Report}, 
      author={Shuai Bai and Yuxuan Cai and Ruizhe Chen and Keqin Chen and Xionghui Chen and Zesen Cheng and Lianghao Deng and Wei Ding and Chang Gao and Chunjiang Ge and Wenbin Ge and Zhifang Guo and Qidong Huang and Jie Huang and Fei Huang and Binyuan Hui and Shutong Jiang and Zhaohai Li and Mingsheng Li and Mei Li and Kaixin Li and Zicheng Lin and Junyang Lin and Xuejing Liu and Jiawei Liu and Chenglong Liu and Yang Liu and Dayiheng Liu and Shixuan Liu and Dunjie Lu and Ruilin Luo and Chenxu Lv and Rui Men and Lingchen Meng and Xuancheng Ren and Xingzhang Ren and Sibo Song and Yuchong Sun and Jun Tang and Jianhong Tu and Jianqiang Wan and Peng Wang and Pengfei Wang and Qiuyue Wang and Yuxuan Wang and Tianbao Xie and Yiheng Xu and Haiyang Xu and Jin Xu and Zhibo Yang and Mingkun Yang and Jianxin Yang and An Yang and Bowen Yu and Fei Zhang and Hang Zhang and Xi Zhang and Bo Zheng and Humen Zhong and Jingren Zhou and Fan Zhou and Jing Zhou and Yuanzhi Zhu and Ke Zhu},
      year={2025},
      eprint={2511.21631},
      archivePrefix={arXiv},
      primaryClass={cs.CV},
      url={https://arxiv.org/abs/2511.21631}, 
}

@misc{qwen35,
    title = {Qwen3.5: Towards Native Multimodal Agents},
    url = {https://qwen.ai/blog?id=qwen3.5},
    author = {Qwen Team},
    month = {February},
    year = {2026}
}

@misc{sage,
      title={SAGE: Training Smart Any-Horizon Agents for Long Video Reasoning with Reinforcement Learning}, 
      author={Jitesh Jain and Jialuo Li and Zixian Ma and Jieyu Zhang and Chris Dongjoo Kim and Sangho Lee and Rohun Tripathi and Tanmay Gupta and Christopher Clark and Humphrey Shi},
      year={2026},
      eprint={2512.13874},
      archivePrefix={arXiv},
      primaryClass={cs.CV},
      url={https://arxiv.org/abs/2512.13874}, 
}

@misc{sketchpad,
      title={Visual Sketchpad: Sketching as a Visual Chain of Thought for Multimodal Language Models}, 
      author={Yushi Hu and Weijia Shi and Xingyu Fu and Dan Roth and Mari Ostendorf and Luke Zettlemoyer and Noah A Smith and Ranjay Krishna},
      year={2024},
      eprint={2406.09403},
      archivePrefix={arXiv},
      primaryClass={cs.CV},
      url={https://arxiv.org/abs/2406.09403}, 
}

@misc{slowfocus,
      title={SlowFocus: Enhancing Fine-grained Temporal Understanding in Video LLM}, 
      author={Ming Nie and Dan Ding and Chunwei Wang and Yuanfan Guo and Jianhua Han and Hang Xu and Li Zhang},
      year={2026},
      eprint={2602.03589},
      archivePrefix={arXiv},
      primaryClass={cs.CV},
      url={https://arxiv.org/abs/2602.03589}, 
}

@misc{spacetools,
      title={SpaceTools: Tool-Augmented Spatial Reasoning via Double Interactive RL}, 
      author={Siyi Chen and Mikaela Angelina Uy and Chan Hee Song and Faisal Ladhak and Adithyavairavan Murali and Qing Qu and Stan Birchfield and Valts Blukis and Jonathan Tremblay},
      year={2026},
      eprint={2512.04069},
      archivePrefix={arXiv},
      primaryClass={cs.CV},
      url={https://arxiv.org/abs/2512.04069}, 
}

@misc{spatialclaw,
      title={SpatialClaw: Rethinking Action Interface for Agentic Spatial Reasoning}, 
      author={Seokju Cho and Ryo Hachiuma and Abhishek Badki and Hang Su and Byung-Kwan Lee and Chan Hee Song and Sifei Liu and Subhashree Radhakrishnan and Seungryong Kim and Yu-Chiang Frank Wang and Min-Hung Chen},
      year={2026},
      eprint={2606.13673},
      archivePrefix={arXiv},
      primaryClass={cs.CV},
      url={https://arxiv.org/abs/2606.13673}, 
}

@misc{sportsqa,
      title={Sports-QA: A Large-Scale Video Question Answering Benchmark for Complex and Professional Sports}, 
      author={Haopeng Li and Andong Deng and Jun Liu and Hossein Rahmani and Yulan Guo and Bernt Schiele and Mohammed Bennamoun and Qiuhong Ke},
      year={2026},
      eprint={2401.01505},
      archivePrefix={arXiv},
      primaryClass={cs.CV},
      url={https://arxiv.org/abs/2401.01505}, 
}

@misc{tempcompass,
      title={TempCompass: Do Video LLMs Really Understand Videos?}, 
      author={Yuanxin Liu and Shicheng Li and Yi Liu and Yuxiang Wang and Shuhuai Ren and Lei Li and Sishuo Chen and Xu Sun and Lu Hou},
      year={2024},
      eprint={2403.00476},
      archivePrefix={arXiv},
      primaryClass={cs.CV},
      url={https://arxiv.org/abs/2403.00476}, 
}

@misc{temporalbench,
      title={TemporalBench: Benchmarking Fine-grained Temporal Understanding for Multimodal Video Models}, 
      author={Mu Cai and Reuben Tan and Jianrui Zhang and Bocheng Zou and Kai Zhang and Feng Yao and Fangrui Zhu and Jing Gu and Yiwu Zhong and Yuzhang Shang and Yao Dou and Jaden Park and Jianfeng Gao and Yong Jae Lee and Jianwei Yang},
      year={2024},
      eprint={2410.10818},
      archivePrefix={arXiv},
      primaryClass={cs.CV},
      url={https://arxiv.org/abs/2410.10818}, 
}

@misc{thyme,
      title={Thyme: Think Beyond Images}, 
      author={Yi-Fan Zhang and Xingyu Lu and Shukang Yin and Chaoyou Fu and Wei Chen and Xiao Hu and Bin Wen and Kaiyu Jiang and Changyi Liu and Tianke Zhang and Haonan Fan and Kaibing Chen and Jiankang Chen and Haojie Ding and Kaiyu Tang and Zhang Zhang and Liang Wang and Fan Yang and Tingting Gao and Guorui Zhou},
      year={2025},
      eprint={2508.11630},
      archivePrefix={arXiv},
      primaryClass={cs.CV},
      url={https://arxiv.org/abs/2508.11630}, 
}

@misc{timeblind,
      title={TimeBlind: A Spatio-Temporal Compositionality Benchmark for Video LLMs}, 
      author={Baiqi Li and Kangyi Zhao and Ce Zhang and Chancharik Mitra and Jean de Dieu Nyandwi and Gedas Bertasius},
      year={2026},
      eprint={2602.00288},
      archivePrefix={arXiv},
      primaryClass={cs.CV},
      url={https://arxiv.org/abs/2602.00288}, 
}

@misc{trajtok,
      title={TrajTok: Learning Trajectory Tokens enables better Video Understanding}, 
      author={Chenhao Zheng and Jieyu Zhang and Jianing Zhang and Weikai Huang and Ashutosh Kumar and Quan Kong and Oncel Tuzel and Chun-Liang Li and Ranjay Krishna},
      year={2026},
      eprint={2602.22779},
      archivePrefix={arXiv},
      primaryClass={cs.CV},
      url={https://arxiv.org/abs/2602.22779}, 
}

@misc{trajvit,
      title={One Trajectory, One Token: Grounded Video Tokenization via Panoptic Sub-object Trajectory}, 
      author={Chenhao Zheng and Jieyu Zhang and Mohammadreza Salehi and Ziqi Gao and Vishnu Iyengar and Norimasa Kobori and Quan Kong and Ranjay Krishna},
      year={2026},
      eprint={2505.23617},
      archivePrefix={arXiv},
      primaryClass={cs.CV},
      url={https://arxiv.org/abs/2505.23617}, 
}

@misc{tvbench,
      title={Lost in Time: A New Temporal Benchmark for VideoLLMs}, 
      author={Daniel Cores and Michael Dorkenwald and Manuel Mucientes and Cees G. M. Snoek and Yuki M. Asano},
      year={2025},
      eprint={2410.07752},
      archivePrefix={arXiv},
      primaryClass={cs.CV},
      url={https://arxiv.org/abs/2410.07752}, 
}

@misc{unipose,
      title={UniPose: A Unified Multimodal Framework for Human Pose Comprehension, Generation and Editing}, 
      author={Yiheng Li and Ruibing Hou and Hong Chang and Shiguang Shan and Xilin Chen},
      year={2025},
      eprint={2411.16781},
      archivePrefix={arXiv},
      primaryClass={cs.CV},
      url={https://arxiv.org/abs/2411.16781}, 
}

@misc{vadar,
      title={Visual Agentic AI for Spatial Reasoning with a Dynamic API}, 
      author={Damiano Marsili and Rohun Agrawal and Yisong Yue and Georgia Gkioxari},
      year={2025},
      eprint={2502.06787},
      archivePrefix={arXiv},
      primaryClass={cs.CV},
      url={https://arxiv.org/abs/2502.06787}, 
}

@misc{videoagentfan,
      title={VideoAgent: A Memory-augmented Multimodal Agent for Video Understanding}, 
      author={Yue Fan and Xiaojian Ma and Rujie Wu and Yuntao Du and Jiaqi Li and Zhi Gao and Qing Li},
      year={2024},
      eprint={2403.11481},
      archivePrefix={arXiv},
      primaryClass={cs.CV},
      url={https://arxiv.org/abs/2403.11481}, 
}

@misc{videoagentwang,
      title={VideoAgent: Long-form Video Understanding with Large Language Model as Agent}, 
      author={Xiaohan Wang and Yuhui Zhang and Orr Zohar and Serena Yeung-Levy},
      year={2024},
      eprint={2403.10517},
      archivePrefix={arXiv},
      primaryClass={cs.CV},
      url={https://arxiv.org/abs/2403.10517}, 
}

@misc{videoo3,
      title={Video-o3: Native Interleaved Clue Seeking for Long Video Multi-Hop Reasoning}, 
      author={Xiangyu Zeng and Zhiqiu Zhang and Yuhan Zhu and Xinhao Li and Zikang Wang and Changlian Ma and Qingyu Zhang and Zizheng Huang and Kun Ouyang and Tianxiang Jiang and Ziang Yan and Yi Wang and Hongjie Zhang and Yali Wang and Limin Wang},
      year={2026},
      eprint={2601.23224},
      archivePrefix={arXiv},
      primaryClass={cs.CV},
      url={https://arxiv.org/abs/2601.23224}, 
}

@misc{videor1,
      title={Video-R1: Reinforcing Video Reasoning in MLLMs}, 
      author={Kaituo Feng and Kaixiong Gong and Bohao Li and Zonghao Guo and Yibing Wang and Tianshuo Peng and Junfei Wu and Xiaoying Zhang and Benyou Wang and Xiangyu Yue},
      year={2025},
      eprint={2503.21776},
      archivePrefix={arXiv},
      primaryClass={cs.CV},
      url={https://arxiv.org/abs/2503.21776}, 
}

@misc{videover,
      title={When Thinking Drifts: Evidential Grounding for Robust Video Reasoning}, 
      author={Mi Luo and Zihui Xue and Alex Dimakis and Kristen Grauman},
      year={2025},
      eprint={2510.06077},
      archivePrefix={arXiv},
      primaryClass={cs.CV},
      url={https://arxiv.org/abs/2510.06077}, 
}

@misc{vinoground,
      title={Vinoground: Scrutinizing LMMs over Dense Temporal Reasoning with Short Videos}, 
      author={Jianrui Zhang and Mu Cai and Yong Jae Lee},
      year={2024},
      eprint={2410.02763},
      archivePrefix={arXiv},
      primaryClass={cs.CV},
      url={https://arxiv.org/abs/2410.02763}, 
}

@misc{vipergpt,
      title={ViperGPT: Visual Inference via Python Execution for Reasoning}, 
      author={Dídac Surís and Sachit Menon and Carl Vondrick},
      year={2023},
      eprint={2303.08128},
      archivePrefix={arXiv},
      primaryClass={cs.CV},
      url={https://arxiv.org/abs/2303.08128}, 
}

@misc{visprog,
      title={Visual Programming: Compositional visual reasoning without training}, 
      author={Tanmay Gupta and Aniruddha Kembhavi},
      year={2022},
      eprint={2211.11559},
      archivePrefix={arXiv},
      primaryClass={cs.CV},
      url={https://arxiv.org/abs/2211.11559}, 
}

@misc{vital,
      title={Thinking With Videos: Multimodal Tool-Augmented Reinforcement Learning for Long Video Reasoning}, 
      author={Haoji Zhang and Xin Gu and Jiawen Li and Chixiang Ma and Sule Bai and Chubin Zhang and Bowen Zhang and Zhichao Zhou and Dongliang He and Yansong Tang},
      year={2025},
      eprint={2508.04416},
      archivePrefix={arXiv},
      primaryClass={cs.CV},
      url={https://arxiv.org/abs/2508.04416}, 
}

@misc{vjepa2,
      title={V-JEPA 2: Self-Supervised Video Models Enable Understanding, Prediction and Planning}, 
      author={Mido Assran and Adrien Bardes and David Fan and Quentin Garrido and Russell Howes and Mojtaba and Komeili and Matthew Muckley and Ammar Rizvi and Claire Roberts and Koustuv Sinha and Artem Zholus and Sergio Arnaud and Abha Gejji and Ada Martin and Francois Robert Hogan and Daniel Dugas and Piotr Bojanowski and Vasil Khalidov and Patrick Labatut and Francisco Massa and Marc Szafraniec and Kapil Krishnakumar and Yong Li and Xiaodong Ma and Sarath Chandar and Franziska Meier and Yann LeCun and Michael Rabbat and Nicolas Ballas},
      year={2025},
      eprint={2506.09985},
      archivePrefix={arXiv},
      primaryClass={cs.AI},
      url={https://arxiv.org/abs/2506.09985}, 
}

@misc{vtoolr1,
      title={VTool-R1: VLMs Learn to Think with Images via Reinforcement Learning on Multimodal Tool Use}, 
      author={Mingyuan Wu and Jingcheng Yang and Jize Jiang and Meitang Li and Kaizhuo Yan and Hanchao Yu and Minjia Zhang and Chengxiang Zhai and Klara Nahrstedt},
      year={2026},
      eprint={2505.19255},
      archivePrefix={arXiv},
      primaryClass={cs.LG},
      url={https://arxiv.org/abs/2505.19255}, 
}

@misc{whichway,
      title={Which Way Did It Move? Diagnosing and Overcoming Directional Motion Blindness in Video-LLMs}, 
      author={Jongseo Lee and Hyuntak Lee and Sunghun Kim and Sooa Kim and Jihoon Chung and Jinwoo Choi},
      year={2026},
      eprint={2605.22823},
      archivePrefix={arXiv},
      primaryClass={cs.CV},
      url={https://arxiv.org/abs/2605.22823}, 
}

@misc{wilor,
      title={WiLoR: End-to-end 3D Hand Localization and Reconstruction in-the-wild}, 
      author={Rolandos Alexandros Potamias and Jinglei Zhang and Jiankang Deng and Stefanos Zafeiriou},
      year={2025},
      eprint={2409.12259},
      archivePrefix={arXiv},
      primaryClass={cs.CV},
      url={https://arxiv.org/abs/2409.12259}, 
}

@misc{mimicplay,
      title={MimicPlay: Long-Horizon Imitation Learning by Watching Human Play}, 
      author={Chen Wang and Linxi Fan and Jiankai Sun and Ruohan Zhang and Li Fei-Fei and Danfei Xu and Yuke Zhu and Anima Anandkumar},
      year={2023},
      eprint={2302.12422},
      archivePrefix={arXiv},
      primaryClass={cs.RO},
      url={https://arxiv.org/abs/2302.12422}, 
}

@misc{hoidetr,
      title={Improving and Evaluating Hand-Object Interaction Detection}, 
      author={Ahmad Darkhalil and Dima Damen and David Fouhey},
      year={2026},
      eprint={2606.17384},
      archivePrefix={arXiv},
      primaryClass={cs.CV},
      url={https://arxiv.org/abs/2606.17384}, 
}

@misc{hdepic,
      title={HD-EPIC: A Highly-Detailed Egocentric Video Dataset}, 
      author={Toby Perrett and Ahmad Darkhalil and Saptarshi Sinha and Omar Emara and Sam Pollard and Kranti Parida and Kaiting Liu and Prajwal Gatti and Siddhant Bansal and Kevin Flanagan and Jacob Chalk and Zhifan Zhu and Rhodri Guerrier and Fahd Abdelazim and Bin Zhu and Davide Moltisanti and Michael Wray and Hazel Doughty and Dima Damen},
      year={2025},
      eprint={2502.04144},
      archivePrefix={arXiv},
      primaryClass={cs.CV},
      url={https://arxiv.org/abs/2502.04144}, 
}

@misc{dwibedi2020countingtimeclassagnostic,
      title={Counting Out Time: Class Agnostic Video Repetition Counting in the Wild}, 
      author={Debidatta Dwibedi and Yusuf Aytar and Jonathan Tompson and Pierre Sermanet and Andrew Zisserman},
      year={2020},
      eprint={2006.15418},
      archivePrefix={arXiv},
      primaryClass={cs.CV},
      url={https://arxiv.org/abs/2006.15418}, 
}

@misc{swift,
      title={SWIFT:A Scalable lightWeight Infrastructure for Fine-Tuning}, 
      author={Yuze Zhao and Jintao Huang and Jinghan Hu and Xingjun Wang and Yunlin Mao and Daoze Zhang and Hong Zhang and Zeyinzi Jiang and Zhikai Wu and Baole Ai and Ang Wang and Wenmeng Zhou and Yingda Chen},
      year={2025},
      eprint={2408.05517},
      archivePrefix={arXiv},
      primaryClass={cs.CL},
      url={https://arxiv.org/abs/2408.05517}, 
}

@misc{videostaragent,
      title={Video-STAR: Reinforcing Open-Vocabulary Action Recognition with Tools}, 
      author={Zhenlong Yuan and Xiangyan Qu and Chengxuan Qian and Rui Chen and Jing Tang and Lei Sun and Xiangxiang Chu and Dapeng Zhang and Yiwei Wang and Yujun Cai and Shuo Li},
      year={2026},
      eprint={2510.08480},
      archivePrefix={arXiv},
      primaryClass={cs.CV},
      url={https://arxiv.org/abs/2510.08480}, 
}

@misc{countix,
      title={Counting Out Time: Class Agnostic Video Repetition Counting in the Wild}, 
      author={Debidatta Dwibedi and Yusuf Aytar and Jonathan Tompson and Pierre Sermanet and Andrew Zisserman},
      year={2020},
      eprint={2006.15418},
      archivePrefix={arXiv},
      primaryClass={cs.CV},
      url={https://arxiv.org/abs/2006.15418}, 
}

@misc{pushupbench,
      title={PushupBench: Your VLM is not good at counting pushups}, 
      author={Shengzhi Li and Jiarun Chen and Karun Sharma and Jiaqi Su and Shichao Pei},
      year={2026},
      eprint={2604.23407},
      archivePrefix={arXiv},
      primaryClass={cs.CV},
      url={https://arxiv.org/abs/2604.23407}, 
}

@misc{repcount,
      title={TransRAC: Encoding Multi-scale Temporal Correlation with Transformers for Repetitive Action Counting}, 
      author={Huazhang Hu and Sixun Dong and Yiqun Zhao and Dongze Lian and Zhengxin Li and Shenghua Gao},
      year={2022},
      eprint={2204.01018},
      archivePrefix={arXiv},
      primaryClass={cs.CV},
      url={https://arxiv.org/abs/2204.01018}, 
}

@misc{VisTA,
      title={VisualToolAgent (VisTA): A Reinforcement Learning Framework for Visual Tool Selection}, 
      author={Zeyi Huang and Yuyang Ji and Anirudh Sundara Rajan and Zefan Cai and Wen Xiao and Haohan Wang and Junjie Hu and Yong Jae Lee},
      year={2025},
      eprint={2505.20289},
      archivePrefix={arXiv},
      primaryClass={cs.CV},
      url={https://arxiv.org/abs/2505.20289}, 
}

@misc{grpo,
      title={DeepSeekMath: Pushing the Limits of Mathematical Reasoning in Open Language Models}, 
      author={Zhihong Shao and Peiyi Wang and Qihao Zhu and Runxin Xu and Junxiao Song and Xiao Bi and Haowei Zhang and Mingchuan Zhang and Y. K. Li and Y. Wu and Daya Guo},
      year={2024},
      eprint={2402.03300},
      archivePrefix={arXiv},
      primaryClass={cs.CL},
      url={https://arxiv.org/abs/2402.03300}, 
}

@misc{videonet,
      title={VideoNet: A Large-Scale Dataset for Domain-Specific Action Recognition}, 
      author={Tanush Yadav and Mohammadreza Salehi and Jae Sung Park and Vivek Ramanujan and Hannaneh Hajishirzi and Yejin Choi and Ali Farhadi and Rohun Tripathi and Ranjay Krishna},
      year={2026},
      eprint={2605.02834},
      archivePrefix={arXiv},
      primaryClass={cs.CV},
      url={https://arxiv.org/abs/2605.02834}, 
}

@misc{qwen38,
    title = {{Qwen3.8-Max}: A New Bar for Coding and Cowork},
    url = {https://qwen.ai/blog?id=qwen3.8},
    author = {{Qwen Team}},
    month = {August},
    year = {2026}
}

@inproceedings{
tis,
title={On the Rollout-Training Mismatch in Modern {RL} Systems},
author={Feng Yao and Liyuan Liu and Dinghuai Zhang and Chengyu Dong and Jingbo Shang and Jianfeng Gao},
booktitle={OPT 2025: Optimization for Machine Learning},
year={2025},
url={https://openreview.net/forum?id=xsonlP8DRV}
}

@misc{lora,
      title={LoRA: Low-Rank Adaptation of Large Language Models}, 
      author={Edward J. Hu and Yelong Shen and Phillip Wallis and Zeyuan Allen-Zhu and Yuanzhi Li and Shean Wang and Lu Wang and Weizhu Chen},
      year={2021},
      eprint={2106.09685},
      archivePrefix={arXiv},
      primaryClass={cs.CL},
      url={https://arxiv.org/abs/2106.09685}, 
}

@inproceedings{vllm,
  title={Efficient Memory Management for Large Language Model Serving with PagedAttention},
  author={Woosuk Kwon and Zhuohan Li and Siyuan Zhuang and Ying Sheng and Lianmin Zheng and Cody Hao Yu and Joseph E. Gonzalez and Hao Zhang and Ion Stoica},
  booktitle={Proceedings of the ACM SIGOPS 29th Symposium on Operating Systems Principles},
  year={2023}
}

@inproceedings{gepa,
  title={{GEPA}: Reflective Prompt Evolution Can Outperform Reinforcement Learning},
  author={Agrawal, Lakshya A and Tan, Shangyin and Soylu, Dilara and Ziems, Noah and Khare, Rishi and Opsahl-Ong, Krista and Singhvi, Arnav and Shandilya, Herumb and Ryan, Michael J and Jiang, Meng and Potts, Christopher and Sen, Koushik and Dimakis, Alexandros G and Stoica, Ion and Klein, Dan and Zaharia, Matei and Khattab, Omar},
  booktitle={International Conference on Learning Representations (ICLR)},
  year={2026}
}

@misc{yolo11_ultralytics,
  author = {Glenn Jocher and Jing Qiu},
  title = {Ultralytics {YOLO11}},
  howpublished = {\url{https://github.com/ultralytics/ultralytics}},
  version = {11.0.0},
  year = {2024},
  url = {https://github.com/ultralytics/ultralytics},
  orcid = {0000-0001-5950-6979, 0000-0003-3783-7069},
  license = {AGPL-3.0}
}
}

\clearpage
\setcounter{page}{1}
\maketitlesupplementary
\appendix

\titlecontents{section}[1.6em]{\vspace{3pt}\small\bfseries}{\hspace*{-1.6em}\makebox[0.9em][r]{\thecontentslabel}\hspace{1em}}{\hspace*{-1.6em}}{\hfill\contentspage}
\titlecontents{subsection}[3.8em]{\small}{\hspace*{-2.2em}\makebox[1.5em][r]{\thecontentslabel}\hspace{1em}}{\hspace*{-2.2em}}{\titlerule*[0.6pc]{.}\contentspage}
\noindent\textbf{\large Contents}\vspace{2pt}
\startcontents[supp]
\printcontents[supp]{}{1}{\setcounter{tocdepth}{2}}
\vspace{0.8em}

\noindent Each pointer to the supplementary material in the main paper is answered in the section listed in Tab.~\ref{tab:supp_map}.

\begin{table}[h]
\centering
\small
\setlength{\tabcolsep}{4pt}
\begin{tabular}{@{}p{0.62\columnwidth}l@{}}
\toprule
Pointer in the main paper & Section \\
\midrule
Full tool descriptions (Fig.~\ref{fig:tools}) & \ref{sec:supp_tooldefs} \\
Tool definitions and outputs (Sec.~\ref{sec:tools}) & \ref{sec:supp_tooldefs}--\ref{sec:supp_replies} \\
Eliciting teacher tool calls (Sec.~\ref{sec:sft}) & \ref{sec:supp_teacher} \\
Evidence perturbations (Sec.~\ref{sec:rl}) & \ref{sec:supp_perturb} \\
Training traces by source (Sec.~\ref{sec:datasets}) & \ref{sec:supp_sftdata} \\
Zero-shot prompt (Sec.~\ref{sec:datasets}) & \ref{sec:supp_protocol} \\
Implementation details (Sec.~\ref{sec:datasets}) & \ref{sec:supp_tools}, \ref{sec:supp_training}, \ref{sec:supp_eval} \\
Perception cost (Sec.~\ref{sec:main_results}) & \ref{sec:supp_cost} \\
\bottomrule
\end{tabular}
\caption{\textbf{Where each pointer to the supplementary material is answered.}}
\label{tab:supp_map}
\end{table}

\section{Measurement Tools}
\label{sec:supp_tools}

\subsection{Tool definitions}
\label{sec:supp_tooldefs}

Tab.~\ref{tab:supp_tools} lists the full text description of each tool and its required arguments as provided to the model.

\begin{table*}[t]
\centering
\small
\setlength{\tabcolsep}{5pt}
\begin{tabular}{@{}p{0.175\textwidth}p{0.42\textwidth}p{0.355\textwidth}@{}}
\toprule
Tool & Description given to the model (verbatim) & Arguments (\emph{required}; default) \\
\midrule
\texttt{get\_pose} & ``Returns tracked-person coverage and up to four separate real keyframes with the observed body skeleton. Use it when body position or timing is unclear, or before measuring a different person.'' & \emph{\texttt{start\_s}}, \emph{\texttt{end\_s}} (numbers); \texttt{person} (string; \texttt{"main"}); \texttt{keyframes} (integer 0--4; 4) \\
\addlinespace
\texttt{count\_repetitions} & ``Returns repetition counts at three prominence levels, peak times and one signal plot, obtaining main-person pose if needed. Use it when counting repeated changes in a joint height, speed or defined joint angle.'' & \emph{\texttt{start\_s}}, \emph{\texttt{end\_s}}; \emph{\texttt{joint}} (string: ``wrist, elbow, knee, ankle, shoulder, hip, pelvis, or hand\_0 through hand\_20 after get\_hand\_pose''); \emph{\texttt{side}} $\in$ \{left, right, none\}; \emph{\texttt{quantity}} $\in$ \{height, speed, angle\} \\
\addlinespace
\texttt{joint\_signal} & ``Returns the signal range, minimum and maximum times, rough trend and one plot, obtaining main-person pose if needed. Use it to compare joint timing or movement magnitude over a window.'' & same as \texttt{count\_repetitions} \\
\addlinespace
\texttt{hand\_object\_view} & ``Returns strongest hand-contact time spans and up to three real hand-and-object crops with boxes drawn. Use it when which hand or what is being handled is unclear.'' & \emph{\texttt{start\_s}}, \emph{\texttt{end\_s}}; \texttt{max\_crops} (integer 0--3; 3) \\
\addlinespace
\texttt{get\_hand\_pose} & ``Returns hand coverage and up to four real hand crops with observed hand skeletons. Use it when hand side or finger geometry is unclear, or before measuring finger joints.'' & \emph{\texttt{start\_s}}, \emph{\texttt{end\_s}}; \texttt{side} $\in$ \{left, right, both\} (both); \texttt{keyframes} (integer 0--4; 4) \\
\bottomrule
\end{tabular}
\caption{\textbf{Tool definitions}, in the order offered. Each is represented as a JSON schema.}
\label{tab:supp_tools}
\end{table*}

\subsection{How the tools compute measurements}
\label{sec:supp_signals}

Each tool computes a simple quantity from the body pose, hand pose, and hand--object contacts estimated as described in Sec.~\ref{sec:implementation}. \texttt{person="main"} is the performer: the most prominent and active person in the clip, scored by detection confidence, size, motion, and closeness to the frame center, and tracked through the clip. Other tracked people can be requested by position, \eg ``person on the left''. Contacts are HOI-DETR~\cite{hoidetr} hand--object detections linked over time into spans; each hand takes its side from the matching WiLoR~\cite{wilor} hand, or is reported as an unknown-side hand, and objects are not named.

Signals are computed from the estimated keypoints in image coordinates: \emph{height} (pixels), \emph{speed} (pixels per second), or \emph{angle}, the angle at a joint between its two neighbors (degrees; \eg shoulder--elbow--wrist for the elbow). \texttt{count\_repetitions} counts the signal's peaks whose prominence is at least 20\%, 35\%, or 50\% of its range (5th to 95th percentile), which gives three counts. \texttt{joint\_signal} reports the signal's minimum and maximum, their times, and whether it ends higher than, lower than, or roughly level with where it starts. \emph{Coverage}, given in each reply, is the fraction of the window on which the pose or signal is observed.

\subsection{Tool replies}
\label{sec:supp_replies}

Tab.~\ref{tab:supp_replies} gives the form of each tool reply sent back to the model. Each reply ends with the number of model turns that remain under our budget of four, \eg, ``\mbox{\texttt{Calls left:\ 2}}''.

\begin{table*}[t]
\centering
\small\frenchspacing
\setlength{\tabcolsep}{5pt}
\begin{tabular}{@{}p{0.175\textwidth}p{0.49\textwidth}p{0.285\textwidth}@{}}
\toprule
Tool & Text (example) & Images \\
\midrule
\texttt{get\_pose} & \texttt{main, 0.00-17.70 s: body coverage 100\%.} & Up to four keyframes with the skeleton drawn \\
\addlinespace
\texttt{get\_hand\_pose} & \texttt{Hands: left coverage 67\%, right coverage 100\%.} & Up to four hand crops with the skeleton drawn \\
\addlinespace
\texttt{count\_repetitions} & \texttt{14 / 14 / 13 repetitions (20 / 35 / 50\% prominence); peaks (s): 1.80, 2.40, 4.00, \ldots, +2 more | \ldots\ | \ldots.} & One plot of the signal with the counted peaks marked at each sensitivity \\
\addlinespace
\texttt{joint\_signal} & \texttt{left\_elbow image-plane angle: 14.19-123.77 DEG; minimum 5.70 s, maximum 1.40 s; rising.} & One plot of the signal \\
\addlinespace
\texttt{hand\_object\_view} & One line per contact, strongest first:\newline \texttt{right hand, 0.80-1.93 s} & Up to three crops of the hand and object, with both boxes drawn \\
\bottomrule
\end{tabular}
\caption{\textbf{Tool replies.} Examples are taken from real recorded tool replies.}
\label{tab:supp_replies}
\end{table*}

\paragraph{Reliability.} Alongside reporting coverage for the requested measurement, a signal reply begins with ``\texttt{Warning: coverage below 70\%.}'' when the signal is defined on less than 70\% of the window, and a count reply with ``\texttt{Warning: sensitivity counts differ by more than 1.}'' when its three reported counts do. When a window has no observed pose or contact, or a call cannot be executed (\eg its arguments name a joint that does not exist), the reply says so instead of returning a measurement.

\section{Interaction Protocol and Prompts}
\label{sec:supp_protocol}

\paragraph{System instruction.}
The system instruction of every turn with tools is:
\begin{quote}
\small\texttt{Think through the question in your reasoning. Call a tool only to get information from the video that you cannot see clearly, such as counts, timing, which hand, or what is being handled. Never call a tool to think or to give your answer. Give your final answer as plain text.}
\end{quote}

\paragraph{Input.}
The user message lists the sampled frames in order, each preceded by a line of text with its timestamp, followed by the clip's duration (``\texttt{The video is 17.7 s long.}'') and the question with its options.

\paragraph{Turn budget.}
We give the model a max budget of four turns during reasoning. A turn may contain several tool calls. If the model has not answered after three turns, the fourth is sent without tools after the user message ``\texttt{Give your final answer now.}'', to ensure an answer is produced. We allow the model a limit of 32,768 output tokens, 2,048 of which are reserved for the final answer (30,720 tokens for thinking).

\paragraph{Zero-shot prompt.}
Row (a) of Tab.~\ref{tab:main} uses exactly the protocol above: the same system instruction, the tool definitions of Tab.~\ref{tab:supp_tools}, and the same budgets and sampling. No tool call is required, and no hint or example is added.

\subsection{Prompt optimization with GEPA}
\label{sec:supp_gepa}

\begin{table}[!htb]
\centering
\small
\setlength{\tabcolsep}{5pt}
\begin{tabular}{@{}lrr@{}}
\toprule
 & HanDyVQA & \begin{tabular}[b]{@{}r@{}}HanDyVQA\\+ RepCount-A\end{tabular} \\
\midrule
Training questions & 215 & 233 \\
Prompt proposals & 40 & 21 \\
Student traces & 515 & 342 \\
Traces with a tool call & 0 & 6 \\
Tool calls & 0 & 12 \\
Traces with usable evidence & 0 & 3 \\
\bottomrule
\end{tabular}
\caption{\textbf{Prompt optimization with GEPA.} The two searches on the untrained Qwen3.5-9B, with questions from HanDyVQA, then from HanDyVQA and RepCount-A. Traces are counted over all candidate prompts, so a question can be answered under several prompts. Neither search found a prompt that met the call-rate constraints.}
\label{tab:supp_gepa}
\end{table}

\begin{table*}[t]
\centering
\small
\setlength{\tabcolsep}{5pt}
\begin{tabular}{@{}p{0.12\textwidth}p{0.22\textwidth}p{0.36\textwidth}p{0.235\textwidth}@{}}
\toprule
Perturbation & Applies to & What changes & Not applicable when \\
\midrule
Disjoint window & \texttt{get\_pose}, \texttt{get\_hand\_pose}, \texttt{joint\_signal} & The call's window is replaced by a window of equal length at the start or the end of the clip that does not overlap it & no such window exists \\
\addlinespace
Other person & \texttt{get\_pose} & The call's person is replaced by another tracked person & one person is tracked \\
\addlinespace
Other signal & \texttt{count\_repetitions}, \texttt{joint\_signal} & The side is switched (left $\leftrightarrow$ right); for a joint without a side, the quantity is replaced by another valid one & no alternative signal is observed in the window \\
\addlinespace
Swap hands & \texttt{get\_hand\_pose}, \texttt{hand\_object\_view} & Left and right are exchanged, and skeletons, crops, and contact lines are regenerated & no hand has a known side \\
\addlinespace
Count shift & \texttt{count\_repetitions} & At each sensitivity, the most prominent uncounted candidate peak at least 0.3\,s from the counted ones is added; if there is none, the least prominent counted peak is dropped. The plot is redrawn & no candidate peak exists \\
\addlinespace
Other contact & \texttt{hand\_object\_view} & The reply is restricted to a contact other than the strongest one, preferring a different object & no other contact exists \\
\addlinespace
Shift time & \texttt{hand\_object\_view} & The crops keep their boxes but take their pixels from a frame at least 2\,s away that lies outside every contact & no such frame exists \\
\bottomrule
\end{tabular}
\caption{\textbf{Evidence perturbations.}}
\label{tab:supp_perturb}
\end{table*}

Before fine-tuning, we tested whether optimizing the prompt alone makes the untrained Qwen3.5-9B call tools. We ran GEPA~\cite{gepa} (v0.1.4), which revises the prompt by reflecting on sampled traces, with Qwen3.8-27B (thinking off) as the reflector. Starting from the system instruction above, the search could rewrite the system instruction (at most 300 tokens) and the sentence of each tool description that says when to use it (Tab.~\ref{tab:supp_tools}); tool names, argument schemas, and the protocol stayed fixed, and no hint, required call, or weight update was used. The student followed the budgets above and sampled with top-$k$ 20 and presence penalty 1.5 (the logit of every token already generated in the turn is lowered by 1.5, which discourages repetition) in addition to the settings of Sec.~\ref{sec:implementation}. A candidate prompt scored its accuracy if at least 30\% of traces with tools offered called a tool and at most 10\% of traces without tools did, and $-1$ otherwise, with ties broken by accuracy on traces that received usable evidence. The reflector saw correctness and a summary of the calls but not the answer.

We ran two small-scale searches from this starting prompt, both on training questions. The first used 215 HanDyVQA questions: its 168 location, object, part, process, and state questions offered \texttt{hand\_object\_view} and \texttt{get\_hand\_pose}, and its 47 action questions offered no tools. The second added counting: it used 97 RepCount-A questions offering \texttt{get\_pose}, \texttt{count\_repetitions}, and \texttt{joint\_signal}, alongside 136 HanDyVQA questions with tools offered as in the first, and its reflector was also given the call rates of the first search.

Neither search found a qualifying prompt (Tab.~\ref{tab:supp_gepa}). On HanDyVQA, 0\% (0/515) of randomly sampled traces used for evaluation called a tool. With RepCount-A counting questions added, 1.8\% (6/342) of traces called a tool, making 12 calls, and only 3 traces produced usable evidence. Both searches stopped at their caps on prompt proposals, so no prompt reached the final selection, and thus we used the system instruction above.

\section{Evidence Perturbations}
\label{sec:supp_perturb}

Tab.~\ref{tab:supp_perturb} lists the set of evidence perturbations that we apply, as well as when these perturbations are not applicable.

\paragraph{Replay.}
A perturbation is applied to one call. The replies of earlier calls are kept exactly; the perturbed call and every later call are executed again, later calls with their original arguments, so that replies that depend on the altered evidence are recomputed. Only the final answering step is regenerated; comparing two regenerated answers, rather than a regenerated answer with the sampled one, removes sampling variation from the test. For the sensitivity analysis of Fig.~\ref{fig:reliance}, every perturbation of every call is tested.

\section{SFT Trace Generation Details}
\label{sec:supp_sft}

\subsection{Eliciting teacher tool calls}
\label{sec:supp_teacher}

The teacher uses the token budgets of Sec.~\ref{sec:supp_protocol} and samples with top-$k$ 20 and presence penalty 1.5 (Sec.~\ref{sec:supp_gepa}) in addition to the settings of Sec.~\ref{sec:implementation}.

\subsection{Training data by source}
\label{sec:supp_sftdata}

The fine-tuning set has 5,974 traces generated from 1,364 questions; Tab.~\ref{tab:supp_sftdata} provides a breakdown of the traces and tool calls per source dataset.

\begin{table}[!htb]
\centering
\small
\setlength{\tabcolsep}{5pt}
\begin{tabular}{@{}lrr@{}}
\toprule
 & Traces & Tool calls \\
\midrule
HanDyVQA~\cite{handyvqa} & 3,265 & 5,874 \\
Countix~\cite{countix} & 872 & 2,999 \\
RepCount-A~\cite{repcount} & 1,049 & 3,387 \\
VideoNet~\cite{videonet} & 472 & 816 \\
Sports-QA~\cite{sportsqa} & 316 & 549 \\
\midrule
Total & 5,974 & 13,625 \\
\bottomrule
\end{tabular}
\caption{\textbf{Fine-tuning set.} Teacher traces from each source dataset retained after filtering with our acceptance criteria (Sec.~\ref{sec:sft}), and the tool calls they contain. The traces are drawn from 18,564 initial traces generated by the teacher.}
\label{tab:supp_sftdata}
\end{table}

\section{Training Details}
\label{sec:supp_training}

\subsection{Fine-tuning}
\label{sec:supp_sfttrain}

Tab.~\ref{tab:supp_sft} lists settings for SFT. The 5,974 traces form 7,308 training sequences (1,334 traces are split in two). The loss of Eq.~\eqref{eq:sft} also covers the end-of-turn token of each of the model's turns. A failed call is one answered with a message of the form ``\texttt{<tool>:\ <STATUS>; <reason>}''; its masked turn remains in the context of later turns.

\begin{table}[!htb]
\centering
\small
\setlength{\tabcolsep}{4pt}
\begin{tabular}{@{}p{0.47\columnwidth}p{0.47\columnwidth}@{}}
\toprule
Setting & Value \\
\midrule
Adapter & scaling 128, dropout 0.05 \\
Adapted layers & every linear layer of the language model \\
Frozen & vision encoder and its projector \\
Epochs & 10 \\
Warm-up & 3\% of the steps \\
Optimizer & AdamW, weight decay 0.1 \\
AdamW $(\beta_1, \beta_2)$ & $(0.9, 0.95)$ \\
Gradient clipping & norm 1.0 \\
Maximum sequence length & 32,768 tokens \\
Frame size & $256^2$ to $512^2$ pixels \\
Precision & bfloat16 \\
\bottomrule
\end{tabular}
\caption{\textbf{Fine-tuning settings} beyond those of Sec.~\ref{sec:implementation}.}
\label{tab:supp_sft}
\end{table}

\subsection{Reinforcement learning}
\label{sec:supp_rl}

Tab.~\ref{tab:supp_rl} lists further settings for reinforcement learning. GRPO rollouts run on six GPUs. The standard deviation in Eq.~\eqref{eq:advantage} is the sample standard deviation of the six rewards.

\begin{table}[!htb]
\centering
\small
\setlength{\tabcolsep}{4pt}
\begin{tabular}{@{}p{0.47\columnwidth}p{0.47\columnwidth}@{}}
\toprule
Setting & Value \\
\midrule
Questions per update & 10 \\
Updates (selected checkpoint) & 250 \\
Optimizer & AdamW, no weight decay \\
Learning-rate schedule & constant \\
Optimizer steps per update & 1 \\
Trained parameters & the fine-tuned adapter, dropout off \\
Sampling & top-$k$ 20, presence penalty 1.5 \\
Precision & bfloat16 model, float32 adapter updates \\
\bottomrule
\end{tabular}
\caption{\textbf{Reinforcement-learning settings} beyond those of Sec.~\ref{sec:rl} and Sec.~\ref{sec:implementation}.}
\label{tab:supp_rl}
\end{table}

\paragraph{Training questions.}
Reinforcement learning draws from 1,276 multiple-choice training questions (1,016 from HanDyVQA, 178 from VideoNet, and 82 from Sports-QA) in a fixed shuffled order, without repeating a question within an update.

\paragraph{Compute.}
One update takes 21.6 minutes on average (15.6 for rollouts and replays, 5.2 for the trainer).

\section{Evaluation Details}
\label{sec:supp_eval}

\paragraph{Benchmarks and scoring.}
Tab.~\ref{tab:benchmarks} gives the number of questions of each benchmark. PushupBench and RepCount-A are open-ended at test time: the model is asked for a single integer (``\texttt{Count the action repetitions in the video. Return a single integer.}'' for RepCount-A). PushupBench answers are read with its released scorer, which takes the number in \texttt{\textbackslash boxed\{\}} or, failing that, the last number in the response; a RepCount-A response is read as the single integer the prompt asks for. Both benchmarks then report off-by-one accuracy (Sec.~\ref{sec:datasets}).

\begin{table}[!htb]
\centering
\small
\setlength{\tabcolsep}{4pt}
\begin{tabular}{@{}lr@{}}
\toprule
Benchmark & Questions \\
\midrule
MotionBench~\cite{motionbench}, action order & 519 \\
MotionBench, repetition count & 400 \\
PushupBench~\cite{pushupbench} & 227 \\
RepCount-A~\cite{repcount} (test) & 152 \\
HanDyVQA~\cite{handyvqa} (test) & 7,926 \\
VideoNet~\cite{videonet} (test) & 4,000 \\
\bottomrule
\end{tabular}
\caption{\textbf{Evaluation benchmarks.} We list question counts per benchmark/question category.}
\label{tab:benchmarks}
\end{table}

\paragraph{Baselines.}
Each baseline runs with the settings of its released code. Open-o3 Video samples frames at 1\,fps (at most 96) and reasons for up to five turns. Video-STAR runs its two turns, tool selection and then classification, with YOLO11~\cite{yolo11_ultralytics} pose estimation and person detection. PyVision-RL chooses its own frames by writing Python code and stops when it answers.

\section{Additional Analyses}
\label{sec:supp_analysis}

\subsection{Which tools are called}
\label{sec:supp_tooluse}

\begin{figure}[!htb]
\centering
\includegraphics[width=\columnwidth]{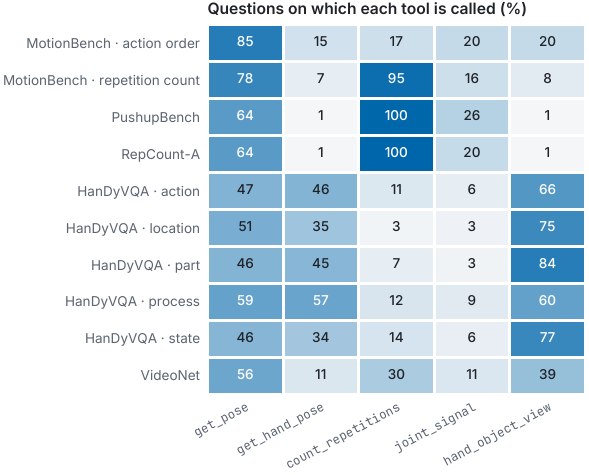}
\caption{\textbf{Tools called by question type} on the questions of Tab.~\ref{tab:main}: the percentage of questions on which \method{} calls each tool at least once. Note that rows do not sum up to 100\% as multiple tools can be called per question.}
\label{fig:supp_tooluse}
\end{figure}

Fig.~\ref{fig:supp_tooluse} shows how often each tool is called during reasoning given a question, stratified by tool and question type, across all questions in Tab.~\ref{tab:main}. MotionBench and HanDyVQA are split by their question categories. Across benchmarks, \method{} frequently composes tool calls to count repetitions or measure joint signals on questions involving repetition counting. Across questions relevant to hand--object understanding (HanDyVQA), \method{} frequently makes calls to inspect hand pose or view hand--object interactions. On average, \method{} composes 2.14 tool calls per question.

\begin{figure}[!htb]
\centering
\includegraphics[width=0.62\columnwidth]{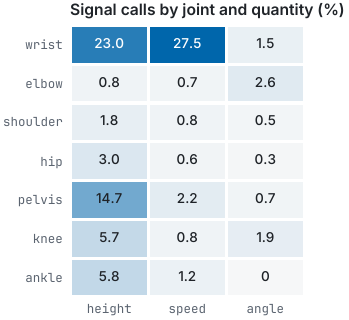}
\caption{\textbf{What the signal tools measure.} Percentage of \texttt{count\_repetitions} and \texttt{joint\_signal} calls by joint and quantity; 4\% of calls name an invalid joint.}
\label{fig:supp_args}
\end{figure}

Fig.~\ref{fig:supp_args} shows what \method{} asks the two signal tools to measure over all calls. Wrist speed and height are most frequently measured, followed by pelvis, ankle, and knee height.

\subsection{Temporal localization of measurements}
\label{sec:supp_composition}

Tab.~\ref{tab:supp_composition} summarizes the calls \method{} makes in the full-benchmark runs of Tab.~\ref{tab:main}; 66.8\% of calls request measurements over a window shorter than 90\% of the clip.

\begin{table}[!htb]
\centering
\small
\setlength{\tabcolsep}{5pt}
\begin{tabular}{@{}lcc@{}}
\toprule
Benchmark & Calls/Q & Window-localized calls (\%) \\
\midrule
MotionBench & 2.56 & 15.4 \\
PushupBench & 3.93 & 25.8 \\
RepCount-A & 3.91 & 16.5 \\
HanDyVQA & 2.19 & 80.5 \\
VideoNet & 1.76 & 59.5 \\
\midrule
All & 2.14 & 66.8 \\
\bottomrule
\end{tabular}
\caption{\textbf{How \method{} composes its calls} in the full-benchmark runs of Tab.~\ref{tab:main}. Calls/Q: tool calls per question. Window-localized calls: calls whose requested measurement window is shorter than 90\% of the clip length.}
\label{tab:supp_composition}
\end{table}

\section{Perception Cost}
\label{sec:supp_cost}

We provide additional details on the cost saved when extracting additional perception via \method{} vs. supplying the model with this perception as an additional input modality. The \textit{perception cost} of a question is the total time required to extract the perceptual evidence we consider---body pose, hand pose, and hand--object detections---across all frames. We time average extractor throughput on NVIDIA A40 GPUs over 1,269 extractions, and report the time it takes for each extractor to run per second of video: 2.2\,s for body pose (GVHMR~\cite{gvhmr}), 5.7\,s for hand pose (WiLoR~\cite{wilor}), and 6.2\,s for contacts (HOI-DETR~\cite{hoidetr}). To measure the cost of \method{} on a question, the windows of a question's tool calls that need an extractor are merged, and the merged length is multiplied by the extractor's compute per second of video. \texttt{get\_pose}, \texttt{count\_repetitions}, and \texttt{joint\_signal} need body pose (hand pose for a finger joint), \texttt{get\_hand\_pose} needs hand pose, and \texttt{hand\_object\_view} needs contacts. Tab.~\ref{tab:supp_cost_weighted} divides the summed perception cost incurred by \method{} by that of running all three extractors over every whole clip. Over the questions of Tab.~\ref{tab:main}, \method{} requires 22.4\%. This is due to \method{}'s choice of only requesting the extractors a question needs (only one extractor is used on 57.9\% of questions), as well as requesting evidence over only the temporal interval of interest instead of the entire video (see Sec.~\ref{sec:supp_composition}).

\begin{table}[!htb]
\centering
\small
\setlength{\tabcolsep}{5pt}
\begin{tabular}{@{}lc@{}}
\toprule
Benchmark & \method{} relative cost (\%) \\
\midrule
MotionBench & 21.6 \\
PushupBench & 15.5 \\
RepCount-A & 15.5 \\
HanDyVQA & 32.0 \\
VideoNet & 16.6 \\
\midrule
All & 22.4 \\
\bottomrule
\end{tabular}
\caption{\textbf{Perception cost} on the questions of Tab.~\ref{tab:main}, as a percentage of the compute of running body pose, hand pose, and contacts over every whole clip.}
\label{tab:supp_cost_weighted}
\end{table}

\section{Additional Qualitative Examples}
\label{sec:supp_qualitative}

\begin{figure*}[t]
\centering
\includegraphics[width=\textwidth]{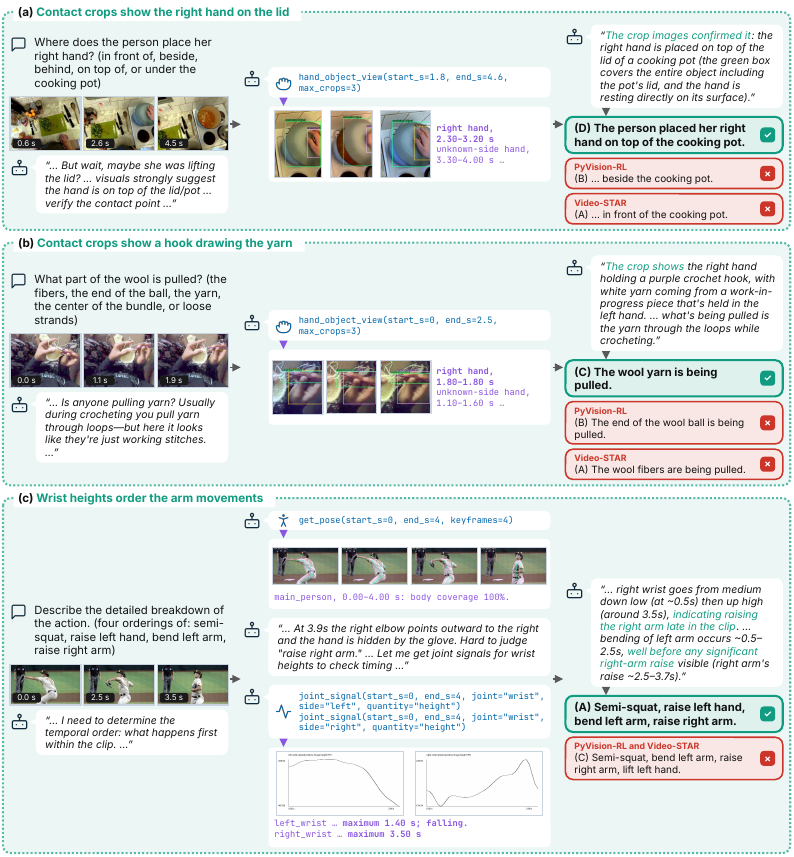}
\caption{\textbf{Additional reasoning traces of \method{},} along with the baselines' answers on these same questions. (a) HanDyVQA, location; (b) HanDyVQA, part; (c) MotionBench, action order.}
\label{fig:supp_qualitative}
\end{figure*}

Fig.~\ref{fig:supp_qualitative} illustrates additional qualitative samples of \method{}. Examples (a) and (b) come from HanDyVQA, and example (c) comes from MotionBench.

\paragraph{(a) Where a hand is placed.} The frames suggest that the right hand ends on the pot, and the model checks the contact over 1.8--4.6\,s. The crops show the right hand resting on the lid (a contact from 2.3 to 3.2\,s), and it answers \emph{on top of the cooking pot}. PyVision-RL answers \emph{beside} the pot and Video-STAR \emph{in front of} it.

\paragraph{(b) Which part is pulled.} The model requests the contacts of the first 2.5\,s. The crops show the right hand working a crochet hook through the yarn while the left hand holds the piece, and it answers that \emph{the yarn} is pulled. The baselines answer \emph{the end of the ball} and \emph{the fibers}.

\paragraph{(c) The order of arm movements.} The model measures the height of both wrists over the 4\,s clip. The left wrist (the glove hand) is highest at 1.4\,s and falls as the arm bends, and the right wrist is highest at 3.5\,s, so the left arm bends before the right arm rises. Both baselines choose an order that ends with lifting the left hand.

\stopcontents[supp]

\end{document}